\documentclass{article}
\usepackage{iclr2027_conference,times}

\usepackage{amsmath,amsfonts,bm}

\def\eqref#1{equation~\ref{#1}}
\def\1{\bm{1}}

\DeclareMathAlphabet{\mathsfit}{\encodingdefault}{\sfdefault}{m}{sl}
\SetMathAlphabet{\mathsfit}{bold}{\encodingdefault}{\sfdefault}{bx}{n}

\usepackage{float}
\usepackage{xcolor}
\usepackage{hyperref}
\hypersetup{colorlinks=true, linkcolor=red!65!black, citecolor=blue!65!black, urlcolor=blue!65!black}
\usepackage{url}
\usepackage{booktabs}
\usepackage{multirow}
\usepackage{graphicx}
\usepackage{pifont}
\newcommand{\cmark}{\ding{51}}
\newcommand{\xmark}{\ding{55}}
\newcommand{\ours}{$\Psi_{0.1}$}

\title{\centering \ours: A Steerable Humanoid VLA Model for\\Long-Horizon Loco-Manipulation}
\author{\hspace*{-\tabcolsep}\parbox[t]{\textwidth}{\centering
\textbf{Hongyi Jing$^{1*}$, Jionghao Wang$^{2*}$, Songlin Wei$^{1*}$, Weiduo Yuan$^{1}$, Liang Heng$^{1}$,}\\
\textbf{Haoyi Lin$^{1}$, Yunwan Fu$^{1}$, Junsoo Kim$^{1}$, Andrew Park$^{1}$, Xiawei Liu$^{1}$,}\\
\textbf{Muchen Xu$^{1}$, Xin Li$^{2}$, Wenping Wang$^{2}$, Di Huang$^{3}$, Yue Wang$^{1}$}\\[4pt]
\mdseries $^{1}$USC Physical Superintelligence Lab \quad $^{2}$Texas A\&M University \quad $^{3}$WorldEngine AI\\
$^{*}$Equal contribution\\[3pt]
\url{https://psi-lab.ai/Psi01/}}\hspace*{-\tabcolsep}}

\iclrfinalcopy

\begin{document}
\maketitle
\lhead{Preprint}

\begin{abstract}

Vision-language-action models predict action chunks efficiently but tend to blindly follow training trajectories when facing out-of-domain tasks. While world models demonstrate more robust generalization, they require longer inference times, which critically hinder humanoid loco-manipulation, where real-time execution is demanded. Combining the best of both, we present $\Psi_{0.1}$, a hybrid humanoid foundation model with unprecedented steerability that enables up to five minutes of autonomous execution on long-horizon, whole-body loco-manipulation tasks.
Specifically, we first train a \textit{predictor}: a time-conditioned image world model that predicts a future image to steer task execution, conditioned on a time horizon and a language instruction.  
We then re-purpose an existing VLA model, which predicts actions from solely the current visual observation, to additionally condition on a future image. 
It acts as a \textit{planner} in action space, outputting actions that steer the humanoid from the current observation toward the future image. 
Finally, we implement a real-time execution pipeline that streams actions to a whole-body \textit{controller}, achieving whole-body control capable of more diverse motions, such as kicking and bending, that are challenging for a decoupled controller.
To obtain steerability, we draw on priors from the existing image generation model and further condition it on the time horizon and language instruction. 
In addition, we pretrain the VLA model with variable-length action chunk prediction, allowing it to develop a better understanding of the dynamics between the current observation and future image.
Compared with baseline methods, $\Psi_{0.1}$ achieves better generalization, more reliable language instruction following, and higher success rates on long-horizon tasks. Through exhaustive experiments across seven real-world tasks, we demonstrate that our model achieves the highest overall performance, outperforming the strongest baseline by 25\% in success rate in novel scenes with unseen objects and layouts, and by 43\% in task progress on cross-task transitions, supporting whole-body loco-manipulation tasks lasting up to five minutes.

\end{abstract}

\section{Introduction}
\label{sec:intro}

\begin{figure}[!t]
  \centering
  \includegraphics[width=\linewidth]{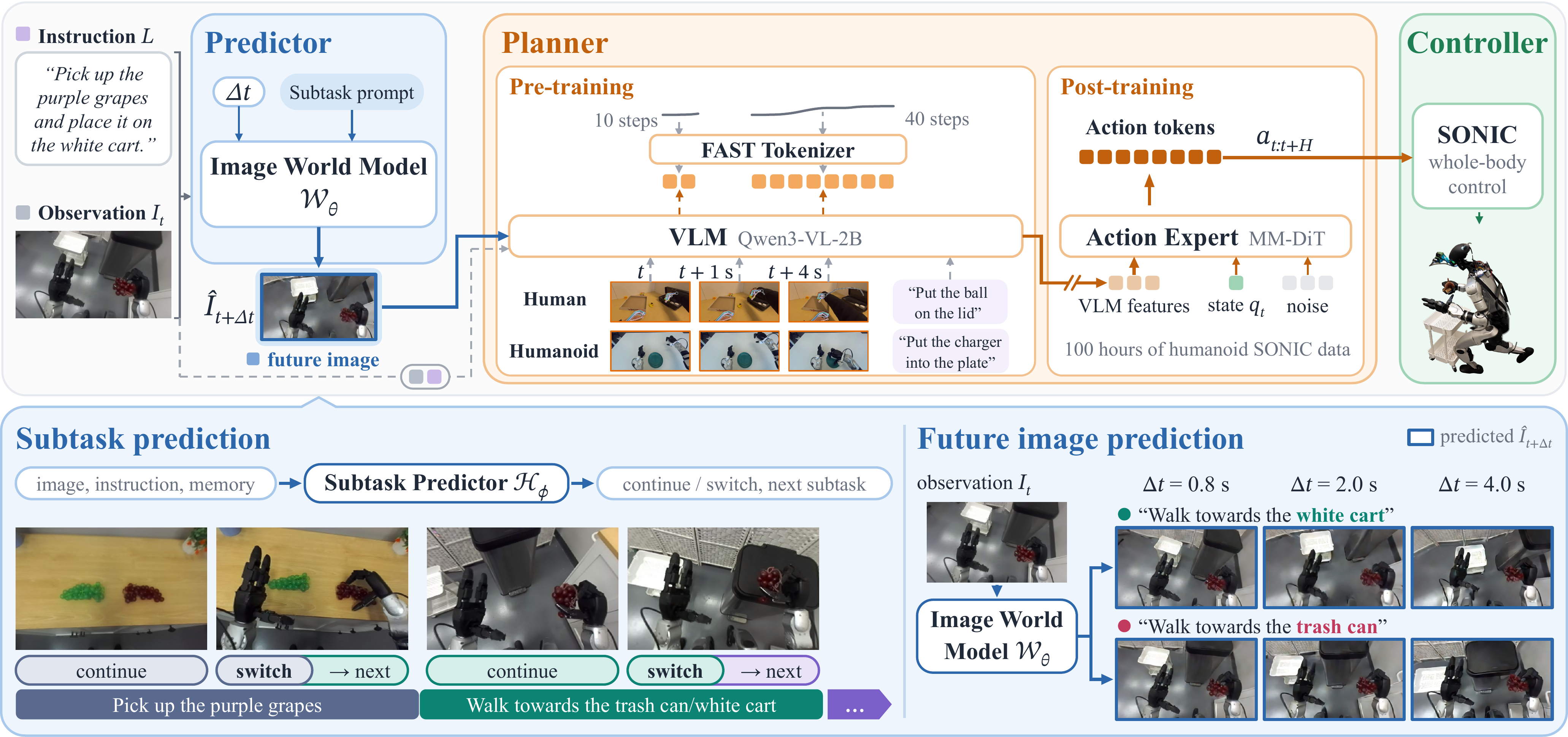}
  \caption{\textbf{\boldmath Overview of \ours{}.} The predictor turns the instruction and the
  current observation into a future image, the planner turns this image into
  whole-body actions, and the SONIC controller executes them. Bottom left: the
  subtask predictor decides when to switch to the next subtask. Bottom right:
  future images predicted from one observation for two prompts at different
  time horizons.}
  \label{fig:overview}
\end{figure}

Foundation models have emerged as a promising approach to general robotics \citep{intelligence2025pi_, bjorck2025gr00t, team2025gemini}, with vision language action models and world action models drawing on large and diverse datasets to connect multimodal understanding with embodied control \citep{dreamzero, ZhangJ-RSS-25, deng2025graspvla}.
Central to this paradigm is generalizability, the ability to transfer learned capabilities to unfamiliar objects, environments, and tasks beyond the training distribution, which is essential for humanoid robots operating in diverse settings. 
One manifestation of this generalizability under unfamiliar conditions is steerability, whereby a humanoid follows language instructions or future images and adapts its whole body actions to achieve the intended outcome in situations beyond its training experience \citep{intelligence2026pi}.
Despite substantial progress, generalizability remains a major limitation of vision language action (VLA) models. 
Compared with large language models, VLA models have access to far less training data \citep{psi0}, making it difficult to achieve similarly broad capabilities in robotics through data scaling alone. 
Existing VLA models often exhibit a tendency to reproduce familiar behaviors without adequately responding to task guidance, particularly when confronted with novel tasks. 
In such situations, they may overlook the target object or language instruction and instead execute an action pattern observed during training, revealing limited steerability beyond the training distribution.

World action models (WAMs) offer another emerging training paradigm that can improve generalizability through future video prediction, although the mechanisms underlying these gains remain unclear \citep{dreamzero, lingbot-va2026, agarwal2025cosmos, yuan2026spatialumidream}. 
One possible explanation is that predicting future observations provides dense supervision beyond action targets, supplying richer learning signals for optimization. 
Another is that video prediction encourages the model to learn visual representations that better support action generation \citep{luo2026being, ma2026dit4dit}. 
We characterize this paradigm, which extends the model’s outputs, i.e., video, while leaving its inputs unchanged, as a form of \textit{implicit steerability}, in which future prediction shapes action generation without introducing explicit goal guidance at the input.

We define \textit{explicit steerability} as the ability to guide a model’s behavior through an additional future image provided alongside the current observation \citep{nguyen2026iclr}. 
Building on this formulation, we introduce \ours, a humanoid foundation model that exhibits unprecedented steerability, demonstrates generalization across multiple tasks on a physical robot, and sustains autonomous execution of whole body locomotion and manipulation up to five minutes.
These capabilities are enabled by a hybrid architecture that decomposes steerability into two stages \citep{cai2026tau_0, team2026gigabrain}. First, the model predicts a future image conditioned on a language instruction and a specified time interval, drawing on the prior knowledge of a pretrained image generation foundation model. Second, a VLA model takes both the current observation and the predicted future image as inputs, using the latter to guide action generation. We find that the language following capabilities inherited by the image world model substantially improve generalization in task execution.

Our system comprises three components (Fig.~\ref{fig:overview}): a \textit{predictor}, a \textit{planner}, and a \textit{controller}. The predictor guides execution by generating future images, while the planner translates this guidance from image space into action space by predicting an action chunk that moves the robot from its current state toward the state depicted in the future image. 
Providing an explicit visual target helps the VLA model ground its actions in the intended outcome and reduces its tendency to reproduce familiar grasping behaviors. 
To develop this capability, we pretrain the planner on 800 hours of egocentric human video from EgoDex \citep{hoque2026egodex}, using an objective that requires the model to predict action chunks of varying lengths from pairs of current and future observations. This objective encourages the model to infer the actions connecting two states from their visual representations.
To support whole body control, we build a real time execution system upon a state of the art whole body controller SONIC \citep{Luo_2026}. We apply real-time action chunking during inference to enable smoother coordination across successive action predictions \citep{black2026real}, supporting behaviors such as bending down and pressing a trash bin pedal with the foot. However, the action token space of SONIC differs substantially from the human hand end effector space used during pretraining. 
To bridge this gap, we curate and retarget 100 hours of real-world robot data into the SONIC token space and validate the resulting trajectories through simulation replay. 

Our contributions are threefold:

1. We introduce \ours, a hybrid humanoid foundation model that combines a predictor, a planner, and a controller to achieve explicit steerability through language instructions and future images, demonstrating generalization across multiple real robot tasks and sustained autonomous execution up to five minutes.

2. We present a time-conditioned image world model that is able to robustly predict future world state that can generalize to novel language instruction and novel tasks. The conditioned time horizon is a key enabler to achieve stable steerability in the image space.

3. We propose a novel pretraining paradigm in which the model predicts variable-length action chunks from two temporal randomly sampled frames in egocentric human videos, enabling it to learn planning directly in the visual space.

\section{Related Work}
\label{sec:related_work}

\paragraph{Vision-language-action models.}
Vision-language-action (VLA) models usually map the current observation and a language
instruction to actions~\citep{zitkovich2023rt2, black2025pi0,
intelligence2025pi_, team2025gemini}, and GR00T N1~\citep{bjorck2025gr00t} and
$\Psi_0$~\citep{psi0} further extend them to humanoid robots. To compensate for scarce
robot data, recent work collects egocentric human video at
scale~\citep{hoque2026egodex, punamiya2026egoverse}, which $\Psi_0$ uses to
pre-train its VLM on human hand actions. Despite this progress, VLAs generalize
poorly beyond their training distribution and tend to replay memorized
trajectories while ignoring the instruction~\citep{zhou2025liberopro,
fei2025liberoplus}. Our planner builds on $\Psi_0$ but additionally takes a
future image as input, and it learns to use this image by predicting
variable-length action sequences between current and future frames, mostly
from human video.

\paragraph{World models for robot control.}
World action models (WAMs) add future prediction to the policy, either by
generating future video together with the actions~\citep{wu2024gr1, jia2026dreamplanefficientreinforcementfinetuning, yuan2026spatialumidream, dreamzero,
lingbot-va2026, nvidia2026cosmos3} or by conditioning the actions on
video-model features or future latents~\citep{ma2026dit4dit, luo2026being}.
The predicted future remains an output or internal feature of the policy while
its inputs stay unchanged, so it shapes the actions only implicitly. Another
line of work generates a goal and passes it to the policy as an input, such as
subgoal images from an image-editing model in SuSIE~\citep{black2024susie} or a
video plan followed by inverse dynamics in UniPi~\citep{du2023unipi}.
$\pi_{0.7}$~\citep{intelligence2026pi} introduces this idea into a generalist
VLA, adding subgoal images of the current subtask to its prompt to guide
long-horizon tasks. GigaBrain-0.7~\citep{team2026gigabrain} further conditions
its action model on the last frame of a predicted subtask video, and the
concurrent $\tau_0$-VLA~\citep{cai2026tau_0} uses predicted outcome images to
choose which subtask to execute next. Unlike these images of subtask
completion, our future image lies a chosen time $\Delta t$ ahead and is
generated as a minimal clip, cheap enough to refresh while the planner keeps
acting.

\paragraph{Humanoid whole-body control.}
A humanoid VLA needs an interface through which its actions reach the whole
body. 
However, previous VLA models~\citep{psi0, bjorck2025gr00t} predict upper-body joint targets while delegating locomotion and posture control to a separate lower-body controller, AMO~\citep{li2025amo}. This decoupled control architecture limits the range of whole-body motions they can perform~\cite{wei2026simple}. In contrast, whole-body teleoperation systems~\citep{ze2025twist2scalableportableholistic, yang2026fastsam3dbody} retarget full-body human motion to humanoid robots, producing datasets such as UnifoLM-WBT~\citep{unitree2026unifolmwbt} that contain demonstrations of coordinated whole-body behaviors. SONIC~\citep{Luo_2026} further scales whole-body motion tracking and provides a token-based interface through which either VR teleoperation or a VLA can control the entire body. This interface enables coordinated behaviors such as bending down to carry a large box or lifting a foot to press a pedal that opens a trash bin. We therefore adopt the SONIC interface: our planner predicts SONIC tokens alongside hand and neck targets and executes them using real-time chunking~\citep{black2026real}. This design enables coordinated motions that are difficult to achieve with decoupled whole-body control architectures.

\section{Method}
\label{sec:method}

\subsection{Problem Formulation}
\label{sec:method_formulation}

We consider a humanoid robot performing a long-horizon task specified by a
language instruction $L$. At time $t$, the robot receives an observation
$o_t = (I_t, q_t)$, consisting of an egocentric image $I_t$ and its
proprioceptive state $q_t$, and predicts an action chunk
$a_{t:t+H} = (a_t, \dots, a_{t+H-1})$ of whole-body commands, which a
low-level controller executes on the robot.

A standard VLA models $\pi(a_{t:t+H} \mid o_t, L)$ and has to infer from the
instruction alone which object to handle, where to go, and when a stage is
finished. World action models build on pretrained video generation models and
generate future frames together with the actions, so the co-generated video
guides the actions only implicitly. \ours{} instead gives the future to the
policy explicitly as an input, an image $I_{t+\Delta t}$ of what the robot
should see $\Delta t$ seconds later, and models
$\pi(a_{t:t+H} \mid o_t, L, I_{t+\Delta t})$. The future image grounds the
instruction in the current scene: it shows which object to handle and where to
bring it, and together with $\Delta t$ it indicates how far the task should
progress by then.

Recorded future frames are available in demonstrations but not when the robot
executes a new task. \ours{} therefore splits the model into a predictor $P$
that generates the future image and a planner $\pi$ that turns it into actions
(Fig.~\ref{fig:overview}),
\begin{equation}
  \hat I_{t+\Delta t} \sim P\!\left(\cdot \mid I_t,\, L,\, \Delta t\right),
  \qquad
  a_{t:t+H} \sim \pi\!\left(\cdot \mid o_t,\, L,\, \hat I_{t+\Delta t}\right).
  \label{eq:ours}
\end{equation}
These two models run asynchronously, with the planner acting on the latest
future image while the predictor refreshes it.
Sections~\ref{sec:method_predictor}--\ref{sec:method_controller} describe the
predictor, the planner, and the whole-body controller that executes the
planner's actions.

\subsection{Predictor: From Instructions to Future Images}
\label{sec:method_predictor}

The instruction steers the humanoid robot through a future image, and the
predictor produces it in two steps (Fig.~\ref{fig:overview}, bottom). A subtask predictor
$\mathcal{H}_\phi$ turns the instruction into the prompt $\ell_k$ of the subtask the
robot is on. An image world model $\mathcal{W}_\theta$ then renders how the scene
should look $\Delta t$ seconds later while this subtask is carried out, $\hat I_{t+\Delta t} \sim \mathcal{W}_\theta\!\left(\cdot \mid I_t,\, \ell_k,\, \Delta t\right).$
Different prompts thus produce
different future images and eventually steer the humanoid action (Fig.~\ref{fig:overview}, bottom right).

\paragraph{Predicting the next subtask.}
A long instruction consists of many subtasks, but the world model needs the prompt
of the current one. $\mathcal{H}_\phi$ is a vision-language model
(Qwen3-VL-4B~\citep{bai2025qwen3vl}) that predicts the next subtask: from the
current image, the instruction, and the subtasks started so far, it decides
whether the current subtask is still going on or is done, and gives the prompt
of the next one, $\left(d_t,\; \ell_{k+1}\right) = \mathcal{H}_\phi\!\left(I_t,\, L,\, \ell_{1:k}\right),
 d_t \in \{\texttt{continue}, \texttt{switch}\}.$
Here $L$ is the single instruction that the user gives for the whole task, and
$\ell_{1:k}$, the list of subtask prompts started so far, serves as the memory of
$\mathcal{H}_\phi$.
When it answers \texttt{switch}, $\ell_{k+1}$ becomes the active prompt (Fig.~\ref{fig:overview}, bottom left). The model also outputs a rough estimate of the progress
of the current subtask. The input also includes the embodiment,
since different embodiments move at different speeds. We train $\mathcal{H}_\phi$
with the next-token loss on subtask annotations of about 70 hours of humanoid
demonstrations with about 37k subtasks. About 35\% of the data is manually annotated and the rest is annotated by an automatic annotator that uses a vision-language model coarsely locates each subtask
boundary, and the joint actions of the humanoid pin it to the frame where the
subtask ends (Appendix~\ref{app:hlp}).

\begin{figure}[t]
  \centering
  \includegraphics[trim=17.2bp 16.8bp 16.5bp 16.8bp,clip,width=\linewidth]{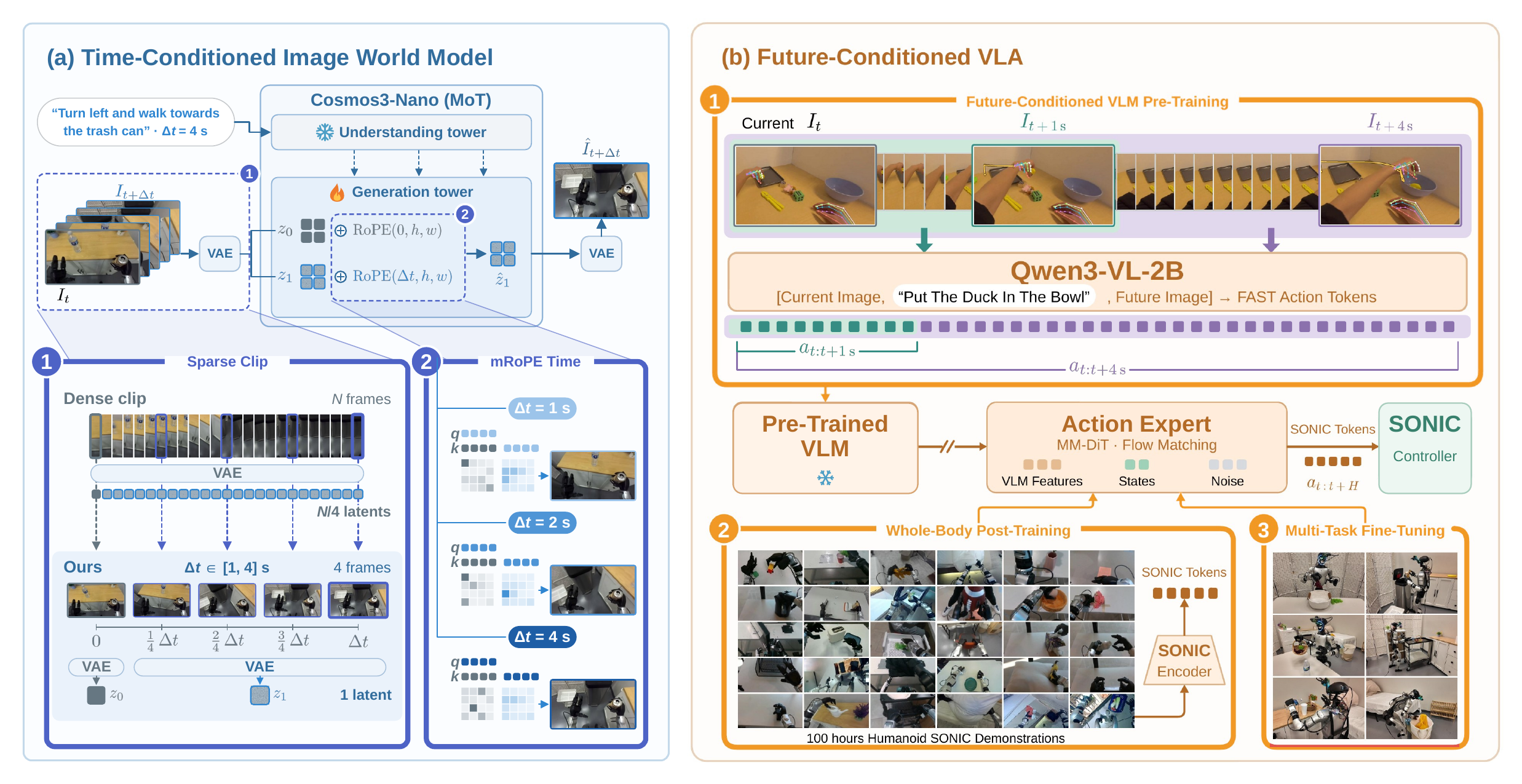}
  \caption{\textbf{\boldmath Architecture of \ours{}.} (a) The image world model builds on the
  generation tower of Cosmos3-Nano and predicts a future image from the current
  observation, a subtask prompt, and $\Delta t$, using a sparse clip and temporal
  rotary position embeddings. (b) The planner is trained in three stages:
  variable-length VLM pre-training on current and future images, post-training
  of the action expert on about 100 hours of humanoid SONIC demonstrations, and
  multi-task fine-tuning. The VLM stays frozen after pre-training.}
  \label{fig:training}
\end{figure}

\paragraph{Predicting the future image.}
$\mathcal{W}_\theta$ is built on the unified model
Cosmos3-Nano~\citep{nvidia2026cosmos3} (Fig.~\ref{fig:training}a). Because of the image-to-video pretraining of Cosmos3-Nano, $\mathcal{W}_\theta$ inherits the ability to render a plausible future of the current scene for a given
instruction. Unlike the video branch of a WAM, which generates a dense clip over
a short time window, $\mathcal{W}_\theta$ needs only one image further ahead. As a result, it generates a single latent frame.
It receives the current image, the active subtask prompt $\ell_k$ and $\Delta t$,
rather than the whole instruction $L$.
The time delta enters in two ways: the caption states it in seconds, and the frame
rate of the clip, set by one of three horizon bins (0.8, 1.6 and 3.2\,s), places
the frames along the time axis of the rotary position embedding of Cosmos3. Trained over a continuous range of $\Delta t$, the
model acquires a sense of time: from the same observation, a larger $\Delta t$
gives more progress (Fig.~\ref{fig:overview}, bottom right), so one model serves tasks of
different pace. We use $\Delta t = 2.4$\,s in all experiments and compare other
values in Appendix~\ref{app:planner_ablation}. The caption also names the embodiment, since
different embodiments move at different speeds. We train only the generation
tower, mostly on about 1.75k hours of human egocentric video
(EgoDex~\citep{hoque2026egodex} and EgoVerse~\citep{punamiya2026egoverse}) together
with humanoid data (Humanoid Everyday~\citep{zhao2025humanoideveryday} and UnifoLM~\citep{unitree2026unifolmwbt}), and then
fine-tune briefly on our in-house humanoid data (Appendix~\ref{app:data}).
The planner then receives the current image, the instruction $L$ and this future
image, not the subtask prompt (Sec.~\ref{sec:method_planner}).

\subsection{Planner: From Future Images to Whole-Body Actions}
\label{sec:method_planner}

The planner follows the architecture of $\Psi_0$~\citep{psi0}. A VLM backbone
(Qwen3-VL-2B~\citep{bai2025qwen3vl}) extracts visual-language features, and a
flow-based MM-DiT action expert generates action chunks from these features and
the proprioceptive state. We extend the VLM input to the current image, the
instruction, and the future image, in this order, so that under causal
attention the future-image tokens attend to both the current observation and
the instruction. The planner is trained in three stages (Fig.~\ref{fig:training}b): we pre-train the VLM to
predict the actions between current and future images, post-train the action
expert on whole-body humanoid data, and fine-tune it on the target tasks.

\paragraph{Pre-training with variable-length action chunks.}
A future image shows the state the robot should reach, and the actions needed
to reach it depend on how far ahead that state lies. We therefore train the VLM
to predict exactly the actions that connect the current observation to the
future image. For a current frame $I_t$, we sample a future frame
$I_{t+\Delta t}$ from the same trajectory with $\Delta t \in [1, 4]$\,s, and the
target is the action sequence $a_{t:t+\Delta t}$ in between. Paired with nearer
or farther futures, the same observation leads to shorter or longer action
sequences with different content, so the VLM has to read the future image to
decide which motion to perform and how far to proceed.

We start from 829 hours of human egocentric video in
EgoDex~\citep{hoque2026egodex}. Following $\Psi_0$, we represent actions in a
48-dimensional end-effector space of wrist poses and fingertip positions of both
hands, expressed relative to the current frame. The actions are downsampled from
30\,Hz to 10\,Hz, giving sequences of 10--40 steps, and tokenized with a FAST
tokenizer~\citep{pertsch2025fast} fitted on sequences of up to 40 steps, which
yields about 300 tokens per sequence on average. The VLM is trained with the
next-token prediction loss on these action tokens $y$,
\begin{equation}
  \mathcal{L}_{\mathrm{pre}} = -\sum_{j} \log p\!\left(y_j \mid y_{<j},\, I_t,\, L,\, I_{t+\Delta t}\right).
  \label{eq:pretrain}
\end{equation}

We then continue pre-training on real-world humanoid demonstrations from
Humanoid Everyday~\citep{zhao2025humanoideveryday} and
UnifoLM-WBT~\citep{unitree2026unifolmwbt} with the same action representation
and objective. At deployment, however, the planner is guided by predicted rather
than real future frames. We therefore generate future images for these
demonstrations with our image world model and use them in place of the
ground-truth frames with probability 0.5, which exposes the VLM to the
imperfections of generated images. In addition, for 25\% of the samples, we use
the end frame of the current subtask (Sec.~\ref{sec:method_predictor}) as the
future image, clipped to 1--4\,s ahead, which gives the VLM a prior on what the
completion of a subtask looks like.

\paragraph{Post-training on whole-body humanoid data.}
We then freeze the VLM and train the action expert to turn its features into
whole-body actions. The training data consists of about 100 hours of humanoid
demonstrations from Humanoid Everyday, UnifoLM-WBT, and $\Psi_0$, together with a small portion of real-world datasets teleoperated directly through SONIC.
Since most of these demonstrations are not recorded in the action space of SONIC,
we first convert their whole-body motions into SONIC motion tokens with the
SONIC v1.1 encoder~\citep{Luo_2026} (Appendix~\ref{app:sonic}). The action expert then learns to generate
these tokens, which the controller executes directly
(Sec.~\ref{sec:method_controller}).

Following $\Psi_0$, the action expert is trained with flow
matching~\citep{lipman2023flow} to generate action chunks of length $H = 30$
from the VLM features and the proprioceptive state. We double
the depth of the action expert to 12 blocks to increase its capacity, and let each
block attend to features from a different VLM layer from shallow to deep,
so that action generation can draw on both
fine-grained visual detail and high-level semantics. We also project the
proprioceptive state into a token prepended to the action tokens, so that
state and actions interact in every block. During post-training,
generated future images again replace ground-truth ones with probability 0.5,
and the state is dropped with probability 0.5 to keep the action expert from
relying on proprioception alone.

\paragraph{Fine-tuning on multiple tasks.}
Finally, we fine-tune the VLA model on demonstrations of various tasks,
including long-horizon whole-body tasks as well as short-horizon tasks that emphasize steerability. 
During fine-tuning, the VLM remains frozen, and only the action expert is optimized. 
Unlike the earlier stages, fine-tuning uses only ground-truth future frames sampled 1--4\,s ahead. 
We empirically found that this avoids the computational cost of running the predictor without a performance drop (Appendix~\ref{app:planner_ablation}).

\subsection{Controller: Real-Time Whole-Body Execution}
\label{sec:method_controller}

\paragraph{Whole-body control through SONIC.}
Humanoid VLAs often rely on a decoupled controller that tracks upper-body
targets and locomotion commands separately, which cannot produce
whole-body motions such as kneeling or stepping on a pedal with the foot to pop open a trashcan. We
instead control the whole body through SONIC~\citep{Luo_2026}, whose encoder
maps human motion into a 64-dimensional motion token and whose control policy
decodes the token into joint-position targets for the 29 body joints. The
planner therefore outputs actions
$a_t = [\,q^{\mathrm{hand}}_t;\, z_t;\, q^{\mathrm{neck}}_t\,] \in \mathbb{R}^{80}$,
consisting of 14-dimensional hand joint targets, a SONIC motion token $z_t$,
and 2-dimensional neck joint targets, and its proprioceptive state $q_t$
contains the positions of all 45 body, hand, and neck joints.

\paragraph{Real-time action chunking.}
To execute action chunks asynchronously without latency-induced
discontinuities at chunk boundaries, we adopt inference-time Real-Time Chunking
(RTC)~\citep{black2026real}, which we empirically found to overfit less than
training-time RTC~\citep{black2025training}. RTC generates each new chunk as an
inpainting problem conditioned on the actions still being executed, and we
normalize its guidance term by its own magnitude to keep the guidance stable
across noise levels (Appendix~\ref{app:rtc}).

\section{Experiments}
\label{sec:experiments}

We evaluate \ours{} on a real humanoid from three aspects: in
Sec.~\ref{sec:exp_real_world}, we compare how reliably \ours{}, VLAs, and WAMs
follow instructions, particularly with novel objects, containers, and layouts;
in Sec.~\ref{sec:exp_long_horizon}, we use the same steering to compose
separate tasks into a routine of several minutes and to steer it into an early
transition unseen in training; and in Sec.~\ref{sec:exp_ablation}, we measure
how much the future-image input, variable-length pre-training, and humanoid
post-training each contribute.

\begin{figure}[H]
  \centering
  \includegraphics[width=\linewidth]{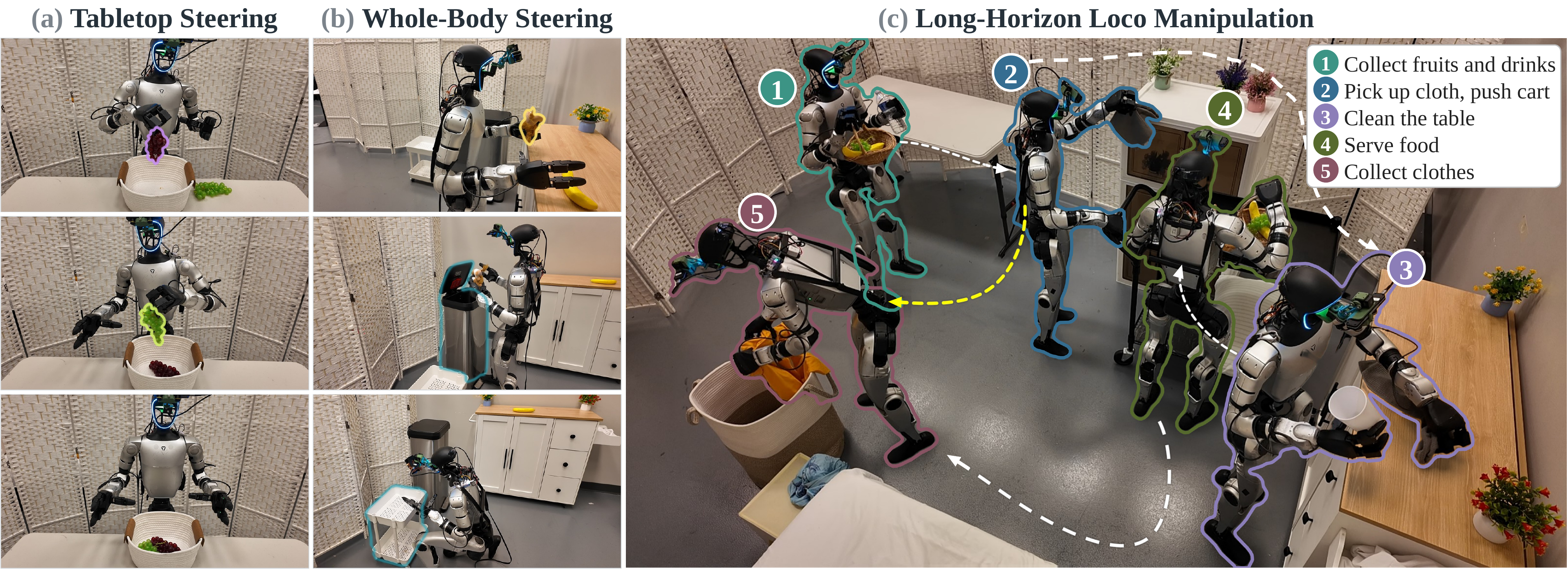}
  \caption{\textbf{\boldmath Real-world tasks performed by \ours{}.} (a) Tabletop steering: pick and place
  purple or green grapes, or retract. (b) Whole-body steering: pick up the lion toy,
  then throw it into the trash bin or place it on the white cart.
  (c) Long-horizon loco-manipulation, with the robot composited at the key moment of
  each task; white dashed arrows give the task order, and the yellow arrow marks
  the unseen early transition from Task~2 directly to Task~5.}
  \label{fig:tasks}
\end{figure}

\subsection{Implementation}
\label{sec:exp_implementation}

\paragraph{Hardware platform.}
We conduct all real-world experiments on a Unitree G1 humanoid with
29 body degrees of freedom (DoFs) and two Dex3-1 dexterous hands, each
with 7 DoFs. We equip the robot with the open-source 2-DoF neck from
TWIST2~\citep{ze2025twist2scalableportableholistic} and mount a ZED Mini camera on it to provide
egocentric visual observations. The actuated neck allows the robot to
reorient its camera, extending visual coverage during locomotion and
manipulation.

\paragraph{Training details.}
The VLM is pre-trained on human and real robot data for 20 days on 32 NVIDIA H100
GPUs, with a constant learning rate of $10^{-4}$ and a global batch size of
1,024, reaching an action prediction L1 error of about 0.025. Given a
ground-truth future image 2.4\,s ahead, the duration of its predicted action
sequence deviates from 2.4\,s by only about 0.3\,s, indicating that the VLM
infers from the future image how long the robot should act. The action expert,
with about 670M parameters, is post-trained for three days on 16 H100 GPUs with
a global batch size of 512 and a cosine learning rate schedule that peaks at
$10^{-4}$ after 1,000 warmup steps. Fine-tuning runs for 40,000 steps with the
same schedule and adds Gaussian noise to the proprioceptive input for
robustness to state variations at deployment. Training details of the predictor
are given in Appendices~\ref{app:hlp} and~\ref{app:data}.

\paragraph{Deployment.}
\ours{} runs locally on two NVIDIA GeForce RTX 5090 GPUs, one for the planner
and the subtask predictor and one for the world model. The subtask predictor is queried once per second and
the world model every 0.8\,s, generating future images $\Delta t = 2.4$\,s
ahead. The
planner always conditions on the most recent future image, and its action
chunks are executed by SONIC with real-time chunking
(Sec.~\ref{sec:method_controller}). Further details are given in
Appendix~\ref{app:deploy}.

\paragraph{Baselines.}
We compare against two WAMs, Cosmos3~\citep{nvidia2026cosmos3} and
DiT4DiT~\citep{ma2026dit4dit}, and two humanoid VLAs, $\Psi_0$~\citep{psi0} and
GR00T N1.7~\citep{bjorck2025gr00t}. Cosmos3 generates future video and
actions jointly within one multimodal model, while DiT4DiT conditions an action
diffusion transformer on intermediate features of a video diffusion
transformer. $\Psi_0$ pre-trains its VLM on egocentric human video and trains a
flow-based action expert on humanoid data, and GR00T N1.7 combines a reasoning
VLM with a diffusion action head and learns manipulation priors from
large-scale egocentric human data. All baselines start from their released
pre-trained weights and are fine-tuned on the same multi-task demonstrations
for the same 40,000 steps as \ours{}.

\subsection{Language Steerability and Generalization}
\label{sec:exp_real_world}

\begin{figure}[t]
  \centering
  \includegraphics[width=\linewidth]{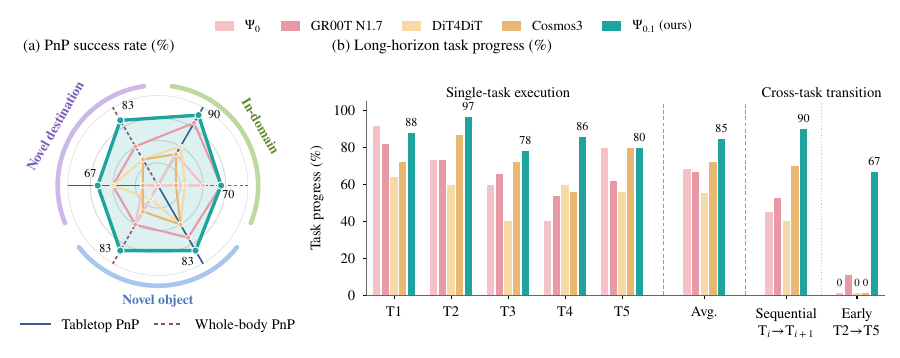}
  \caption{\textbf{Real-world results.} (a) Success rate on tabletop and whole-body PnP.
  The outer arcs group the settings into in-domain, novel object, and novel
  destination (a novel container for tabletop PnP and a novel layout for
  whole-body PnP), with 10 trials per in-domain setting and 6 per novel
  setting. (b) Task progress on the long-horizon routine, evaluated on
  single-task execution (T1--T5), on average over the full routine (Avg.), and on
  cross-task transitions, either in the original order (Sequential) or from
  Task~2 directly to Task~5 (Early).}
  \label{fig:main_results}
\end{figure}

We evaluate language steering on two pick-and-place (PnP) tasks
(Fig.~\ref{fig:tasks}a,b). In tabletop
PnP, the robot stands at a table with two objects and a container, and the
instruction specifies which object to place and in which order. In whole-body
PnP, the robot picks up the instructed object and carries it to the instructed
destination. It either walks to a trash bin, opens the lid by stepping on its
pedal, and discards the object, or walks to a low cart, kneels on one knee to
place the object, and stands back up. Beyond the in-domain setting, we test
novel objects and containers in tabletop PnP, and novel objects and layouts of
the bin and cart in whole-body PnP (Appendix~\ref{app:env}). We run 10 trials
per in-domain setting and 6 per novel setting and report success rate (SR),
which requires completing all stages without assistance, and Task Progress,
the fraction of completed milestones. When a stage fails, an evaluator
intervenes so that later stages can still be evaluated, without crediting the
assisted stage.

As shown in Fig.~\ref{fig:main_results}a, \ours{} achieves the highest or
tied-highest success rate in every setting. In the in-domain settings, it
performs slightly better than the strongest baseline, whereas in the novel
settings it outperforms all baselines by a large margin and performs nearly as
well as in-domain. $\Psi_0$ fails completely with novel tabletop objects and
novel layouts, mechanically repeating motions from training instead of
following the instruction, and the two WAMs do not consistently outperform the
VLAs, suggesting that co-generated video alone does not make a policy follow
instructions well in unfamiliar scenes. Guided by a future image of the current
scene, \ours{} remains steerable when the objects and destinations change.

\subsection{Long-Horizon Planning and Task Composition}
\label{sec:exp_long_horizon}

We next test whether steering can chain tasks that are demonstrated separately
into a long-horizon routine. In one household environment, we collect 40
demonstrations for each of five tasks (Fig.~\ref{fig:tasks}c; see
Fig.~\ref{fig:setup_long} in the appendix for the full procedure): collecting fruits and drinks (Task~1),
picking up a cloth and pushing a cart (Task~2), cleaning the table (Task~3),
pouring water and serving food (Task~4), and collecting clothes into a laundry
basket (Task~5). Each demonstration covers a single task, so no
demonstration shows the full routine that the five tasks form when performed in
order. \ours{} completes this routine in about five minutes on average.

\begin{figure}[!htb]
  \centering
  \includegraphics[width=\linewidth]{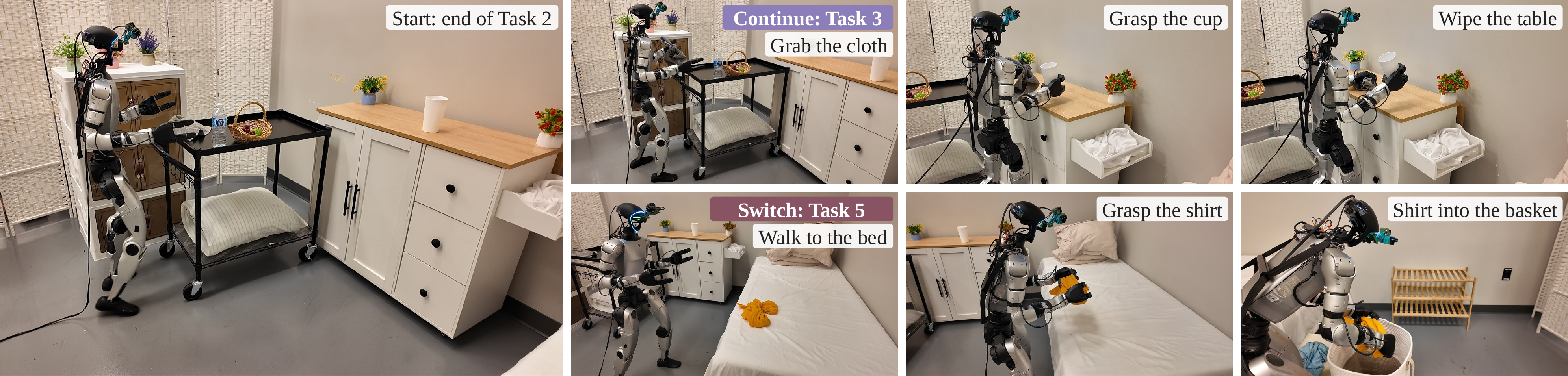}
  \caption{\textbf{Steering at the task level.} From the same state at the end
  of Task~2 (left), the robot either continues with Task~3 as in training (top
  row) or, when instructed, switches directly to Task~5 (bottom row), a
  transition that appears in only one fine-tuning demonstration.}
  \label{fig:task_steering}
\end{figure}

Beyond the sequential transitions between consecutive tasks, we test an early
transition, in which the robot is instructed to go from Task~2 directly to
Task~5, skipping Tasks~3 and~4 (yellow arrow in Fig.~\ref{fig:tasks}c; both
continuations are shown in Fig.~\ref{fig:task_steering}). In the training data, the end of Task~2 is
always followed by the start of Task~3, so the scene from which the robot must
begin Task~5 is unseen.
We therefore provide a single demonstration of the early transition as one-shot
guidance, add it to the multi-task data, and continue fine-tuning each method
for 2,000 steps. For \ours{}, only the planner is fine-tuned, and the predictor
is used as is. This setting tests whether a policy can be steered into a new
task order from minimal data.

We report Task Progress for each task and its average over the full routine,
where the average weights the milestones of all stages. For a cross-task
transition, we check whether the robot completes the first milestone of the
next task after finishing the current one, and report this for the sequential
transitions, averaged over the four transitions of the original order
(Task~1$\rightarrow$2 through Task~4$\rightarrow$5), and for the early
transition from Task~2 to Task~5.
Each method runs the full routine 10 times under the intervention protocol of
Appendix~\ref{app:long_protocol}. \ours{} completes the entire routine without any assistance
in 30\% of the runs, and no baseline does (Table~\ref{tab:long_protocol}).

As shown in Fig.~\ref{fig:main_results}b, \ours{} outperforms all baselines
on average in single-task execution, reflecting precise execution of the
in-domain tasks. On cross-task transitions, it surpasses all baselines by a
wide margin, both on the sequential transitions and on the early transition,
where a single demonstration suffices to steer it into the new task order. These results highlight how much explicit visual guidance
contributes to steering the policy across long-horizon tasks.

\subsection{Ablation Study}
\label{sec:exp_ablation}

We ablate the planner on tabletop and whole-body PnP with 20 trials per task,
10 in the in-domain setting and 10 in the novel settings of
Sec.~\ref{sec:exp_real_world}, using the same success criterion.
Table~\ref{tab:ablation_progress} lists the variants by how the VLM is pre-trained
(on the current image only or on current and future images, and with which
action target), whether the planner receives a future image as input, and
whether the action expert is post-trained on humanoid data. In all variants, the VLM is frozen and only
the action expert is fine-tuned on the same task data.

\begin{table}[t]
  \centering
  \small
  \caption{Ablation of the planner. Each row adds or removes one component;
  row~(f) is the full \ours{}. Success is reported as successful trials out
  of 20.}
  \label{tab:ablation_progress}
  \setlength{\tabcolsep}{4.5pt}
  \begin{tabular}{@{}lllccccc@{}}
    \toprule
    & & \multicolumn{2}{c}{VLM pre-training}
    & \multicolumn{2}{c}{Planner}
    & \multicolumn{2}{c}{Success} \\
    \cmidrule(lr){3-4}\cmidrule(lr){5-6}\cmidrule(l){7-8}
    & VLM & Images & Action target
    & \begin{tabular}[c]{@{}c@{}}Future-image\\input\end{tabular}
    & \begin{tabular}[c]{@{}c@{}}Humanoid\\post-training\end{tabular}
    & \begin{tabular}[c]{@{}c@{}}Tabletop\\PnP\end{tabular}
    & \begin{tabular}[c]{@{}c@{}}Whole-body\\PnP\end{tabular} \\
    \midrule
    (a) & $\Psi_0$ & Current only    & Next action     & \xmark & \xmark & 3/20 & 4/20 \\
    (b) & Qwen3-VL & --              & --              & \cmark & \xmark & 9/20 & 7/20 \\
    (c) & $\Psi_0$ & Current only    & Next action     & \cmark & \xmark & 11/20 & 9/20 \\
    (d) & Ours     & Current, future & Fixed-length    & \cmark & \xmark & 10/20 & 9/20 \\
    (e) & Ours     & Current, future & Variable-length & \cmark & \xmark & 14/20 & 13/20 \\
    \midrule
    (f) & Ours     & Current, future & Variable-length & \cmark & \cmark & \textbf{15/20} & \textbf{16/20} \\
    \bottomrule
  \end{tabular}
\end{table}

\paragraph{Future-image input.}
With the same $\Psi_0$ VLM, adding the future image (a$\rightarrow$c) raises success from 3/20 to
11/20 on tabletop PnP and from 4/20 to 9/20 on whole-body PnP. The future image
already steers the planner even though this VLM was never pre-trained on
current and future image pairs. Appendix~\ref{app:goal_cases} analyzes all logged rollouts
to show when the future image helps the planner and when an inaccurate one misleads it.

\paragraph{VLM pre-training.}
Starting from Qwen3-VL without action pre-training, the single-image
pre-training of $\Psi_0$ (b$\rightarrow$c) improves success from 9/20 to 11/20 on tabletop PnP
and from 7/20 to 9/20 on whole-body PnP.
Surprisingly, pre-training on current and future image pairs with a
fixed-length action target (d) brings no further gain (10/20 and 9/20). One explanation is that a fixed-length target stays the same
whether the future image lies 1 or 4\,s ahead, so the image adds little to the
prediction. The VLM can then learn to ignore it as noise and fall back on the
current image, losing the temporal cues that the future image is meant to
provide. Tying the length of the action sequence to the future image (e) instead
raises success to 14/20 and 13/20, suggesting that variable-length
pre-training teaches the VLM to read the future image and gives the planner
stronger steerability.

\begin{figure}[H]
  \centering
  \includegraphics[width=\linewidth]{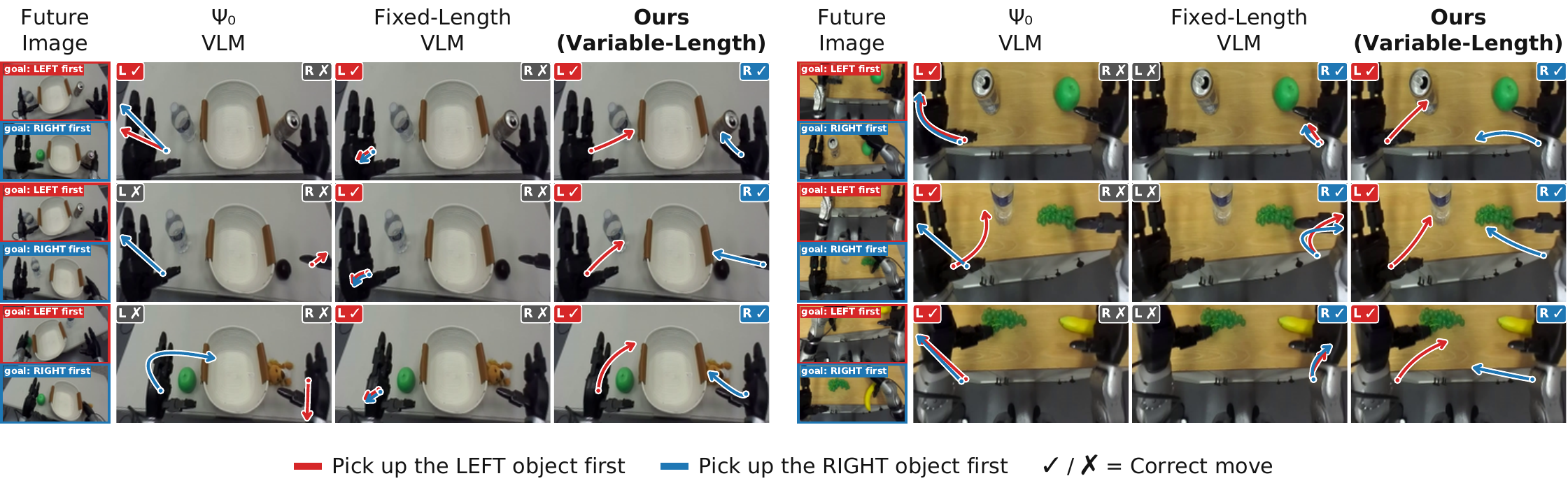}
  \caption{\textbf{VLM steerability.} Projected wrist trajectories decoded from FAST action tokens for two instruction--future-image pairs (red/blue) sharing the same current observation. Checks/crosses indicate whether the moving hand matches the target.}
  \label{fig:vlm_steerability}
\end{figure}

To inspect the pre-trained VLMs directly, Fig.~\ref{fig:vlm_steerability}
visualizes their decoded wrist trajectories in scenes unseen during pre-training,
without task-specific fine-tuning. For each current observation, we provide two
instruction--future-image pairs. The $\Psi_0$ VLM, pre-trained on single images,
does not reliably follow the target when given the unfamiliar two-image input.
Fixed-length pre-training produces largely unchanged predictions across the two
targets, consistent with weak use of the future image. In contrast, the
variable-length VLM of \ours{} changes its predicted motion toward the requested
target in these examples.

\paragraph{Humanoid post-training.}
With our VLM and the future image, post-training the action expert on humanoid
data (e$\rightarrow$f) further raises success from 14/20 to 15/20 on tabletop PnP and from 13/20
to 16/20 on whole-body PnP, as the action
expert learns to turn the visual guidance into whole-body motion before
task-specific fine-tuning. Ablations of the predictor, including its inference
speed, future-image quality, and subtask prediction, are reported in
Appendix~\ref{app:ablation}.

\section{Conclusion}
\label{sec:conclusion}

We presented \ours{}, a humanoid foundation model that makes whole-body
behavior explicitly steerable through future images. Instead of letting
co-generated video guide the actions implicitly, \ours{} feeds a predicted
future image to the policy as an input: a predictor renders how the scene
should look after a time delta, a planner pre-trained with variable-length
action chunks turns this image into actions, and a real-time controller
executes them as whole-body motion. In real-world experiments, this explicit
visual guidance keeps the humanoid steerable with novel objects and
destinations, chains separately demonstrated tasks into routines of up to five
minutes, and steers the robot into a new task order from a single
demonstration. The performance of \ours{} is
currently bounded by the quality of the predicted future images, and the
predictor needs to scale to more data to generate reliable future images in
more diverse novel scenes. In future work, we plan to integrate an agent for
high-level reasoning into the predictor, moving toward a general-purpose
predictor that reasons about tasks and generates the corresponding future
images.

\section*{Acknowledgments}

We thank Jiawei Yang and Junjie Ye for the early discussions that shaped the initial direction of this project, and Yiqi Zhao for supplying replacement parts for the maintenance of our robots. The USC Physical Superintelligence Lab acknowledges generous support from Toyota Research Institute, Dolby, Google DeepMind, Capital One, Nvidia,  Bosch, VinMotion, Meta, and Qualcomm. Yue Wang is also supported by a Powell Research Award.

\bibliography{iclr2027_conference}

\begin{thebibliography}{46}
\providecommand{\natexlab}[1]{#1}
\providecommand{\url}[1]{\texttt{#1}}
\expandafter\ifx\csname urlstyle\endcsname\relax
  \providecommand{\doi}[1]{doi: #1}\else
  \providecommand{\doi}{doi: \begingroup \urlstyle{rm}\Url}\fi

\bibitem[Bai et~al.(2025)Bai, Cai, Chen, Chen, Chen, Cheng, Deng, Ding, Gao, Ge, et~al.]{bai2025qwen3vl}
Shuai Bai, Yuxuan Cai, Ruizhe Chen, Keqin Chen, Xionghui Chen, Zesen Cheng, Lianghao Deng, Wei Ding, Chang Gao, Chunjiang Ge, et~al.
\newblock {Qwen3-VL} technical report.
\newblock \emph{arXiv preprint arXiv:2511.21631}, 2025.

\bibitem[Bjorck et~al.(2025)Bjorck, Casta{\~n}eda, Cherniadev, Da, Ding, Fan, Fang, Fox, Hu, Huang, et~al.]{bjorck2025gr00t}
Johan Bjorck, Fernando Casta{\~n}eda, Nikita Cherniadev, Xingye Da, Runyu Ding, Linxi Fan, Yu~Fang, Dieter Fox, Fengyuan Hu, Spencer Huang, et~al.
\newblock {GR00T} {N1}: An open foundation model for generalist humanoid robots.
\newblock \emph{arXiv preprint arXiv:2503.14734}, 2025.

\bibitem[Black et~al.(2024)Black, Nakamoto, Atreya, Walke, Finn, Kumar, and Levine]{black2024susie}
Kevin Black, Mitsuhiko Nakamoto, Pranav Atreya, Homer Walke, Chelsea Finn, Aviral Kumar, and Sergey Levine.
\newblock Zero-shot robotic manipulation with pretrained image-editing diffusion models.
\newblock In \emph{International Conference on Learning Representations}, 2024.

\bibitem[Black et~al.(2025{\natexlab{a}})Black, Brown, Driess, Esmail, Equi, Finn, Fusai, Groom, et~al.]{black2025pi0}
Kevin Black, Noah Brown, Danny Driess, Adnan Esmail, Michael Equi, Chelsea Finn, Niccolo Fusai, Lachy Groom, et~al.
\newblock {$\pi_0$}: A vision-language-action flow model for general robot control.
\newblock In \emph{Robotics: Science and Systems}, 2025{\natexlab{a}}.
\newblock \doi{10.15607/RSS.2025.XXI.010}.

\bibitem[Black et~al.(2025{\natexlab{b}})Black, Galliker, and Levine]{black2026real}
Kevin Black, Manuel Galliker, and Sergey Levine.
\newblock Real-time execution of action chunking flow policies.
\newblock \emph{Advances in Neural Information Processing Systems}, 38:\penalty0 37596--37620, 2025{\natexlab{b}}.

\bibitem[Black et~al.(2025{\natexlab{c}})Black, Ren, Equi, and Levine]{black2025training}
Kevin Black, Allen~Z Ren, Michael Equi, and Sergey Levine.
\newblock Training-time action conditioning for efficient real-time chunking.
\newblock \emph{arXiv preprint arXiv:2512.05964}, 2025{\natexlab{c}}.

\bibitem[Cai et~al.(2026)Cai, Cai, Chen, Chen, Chen, Feng, Hou, Huang, Jiang, Ju, et~al.]{cai2026tau_0}
Xiaowei Cai, Yunuo Cai, Bingao Chen, Jingxiao Chen, Zhi Chen, Siyuan Feng, Tengyu Hou, Jingshun Huang, Han Jiang, Runkun Ju, et~al.
\newblock $\tau_0$-{VLA}: a hierarchical robot foundation model with world-model-guided test-time computation.
\newblock \emph{arXiv preprint arXiv:2608.16885}, 2026.

\bibitem[Deng et~al.(2025{\natexlab{a}})Deng, Zhu, Li, Gou, Li, Wang, Zhong, Yu, Nie, Song, Shi, and Fan]{deng2025bagel}
Chaorui Deng, Deyao Zhu, Kunchang Li, Chenhui Gou, Feng Li, Zeyu Wang, Shu Zhong, Weihao Yu, Xiaonan Nie, Ziang Song, Guang Shi, and Haoqi Fan.
\newblock Emerging properties in unified multimodal pretraining.
\newblock \emph{arXiv preprint arXiv:2505.14683}, 2025{\natexlab{a}}.

\bibitem[Deng et~al.(2025{\natexlab{b}})Deng, Yan, Wei, Ma, Yang, Chen, Zhang, Yang, Zhang, Cui, Zhang, and Wang]{deng2025graspvla}
Shengliang Deng, Mi~Yan, Songlin Wei, Haixin Ma, Yuxin Yang, Jiayi Chen, Zhiqi Zhang, Taoyu Yang, Xuheng Zhang, Heming Cui, Zhizheng Zhang, and He~Wang.
\newblock Grasp{VLA}: a grasping foundation model pre-trained on billion-scale synthetic action data.
\newblock In \emph{9th Annual Conference on Robot Learning}, 2025{\natexlab{b}}.
\newblock URL \url{https://openreview.net/forum?id=zEC8TOXDkH}.

\bibitem[Du et~al.(2023)Du, Yang, Dai, Dai, Nachum, Tenenbaum, Schuurmans, and Abbeel]{du2023unipi}
Yilun Du, Sherry Yang, Bo~Dai, Hanjun Dai, Ofir Nachum, Josh Tenenbaum, Dale Schuurmans, and Pieter Abbeel.
\newblock Learning universal policies via text-guided video generation.
\newblock In \emph{Advances in Neural Information Processing Systems}, volume~36, 2023.
\newblock URL \url{https://proceedings.neurips.cc/paper_files/paper/2023/hash/1d5b9233ad716a43be5c0d3023cb82d0-Abstract-Conference.html}.

\bibitem[Fei et~al.(2025)Fei, Wang, Shi, Dai, Cai, Qian, Ji, He, et~al.]{fei2025liberoplus}
Senyu Fei, Siyin Wang, Junhao Shi, Zihao Dai, Jikun Cai, Pengfang Qian, Li~Ji, Xinzhe He, et~al.
\newblock {LIBERO-Plus}: In-depth robustness analysis of vision-language-action models.
\newblock \emph{arXiv preprint arXiv:2510.13626}, 2025.

\bibitem[{Gemini Robotics} et~al.(2025){Gemini Robotics}, Abeyruwan, Ainslie, Alayrac, Arenas, Armstrong, Balakrishna, Baruch, Bauza, Blokzijl, et~al.]{team2025gemini}
{Gemini Robotics}, Saminda Abeyruwan, Joshua Ainslie, Jean-Baptiste Alayrac, Montserrat~Gonzalez Arenas, Travis Armstrong, Ashwin Balakrishna, Robert Baruch, Maria Bauza, Michiel Blokzijl, et~al.
\newblock {Gemini Robotics}: Bringing {AI} into the physical world.
\newblock \emph{arXiv preprint arXiv:2503.20020}, 2025.

\bibitem[{GigaBrain Team} et~al.(2026){GigaBrain Team}, Ye, Sun, Jin, Cheng, Shi, Shang, Zhang, Huang, Wang, et~al.]{team2026gigabrain}
{GigaBrain Team}, Angen Ye, Axiang Sun, Can Jin, Chenxi Cheng, Chong Shi, Dengke Shang, Dingqian Zhang, Guan Huang, Guangqiang Wang, et~al.
\newblock {GigaBrain-0.7}: Scaling embodied foundation models to emergent capabilities with a three-system architecture.
\newblock \emph{arXiv preprint arXiv:2608.15875}, 2026.

\bibitem[Hoque et~al.(2026)Hoque, Huang, Yoon, Sivapurapu, and Zhang]{hoque2026egodex}
Ryan Hoque, Peide Huang, David~J. Yoon, Mouli Sivapurapu, and Jian Zhang.
\newblock {EgoDex}: Learning dexterous manipulation from large-scale egocentric video.
\newblock In \emph{International Conference on Learning Representations}, 2026.

\bibitem[Jia et~al.(2026)Jia, Yuan, Shi, Guizilini, Mao, and Wang]{jia2026dreamplanefficientreinforcementfinetuning}
Emily Yue-Ting Jia, Weiduo Yuan, Tianheng Shi, Vitor Guizilini, Jiageng Mao, and Yue Wang.
\newblock Dreamplan: Efficient reinforcement fine-tuning of vision-language planners via video world models, 2026.
\newblock URL \url{https://arxiv.org/abs/2603.16860}.

\bibitem[Li et~al.(2026{\natexlab{a}})Li, Wang, Wang, Lei, Wang, Chai, Hu, Zheng, Wang, Li, Wang, and Fan]{li2026ditar}
Dayou Li, Jionghao Wang, Peihao Wang, Jiuzhou Lei, Hao Wang, Jichen Chai, Hezhen Hu, Minghui Zheng, Zhangyang Wang, Xin Li, Wenping Wang, and Zhiwen Fan.
\newblock Disentangling task-relevant latent dynamics for reward modeling.
\newblock \emph{arXiv preprint arXiv:2610.14159}, 2026{\natexlab{a}}.

\bibitem[Li et~al.(2025)Li, Cheng, Huang, Yang, Qiu, and Wang]{li2025amo}
Jialong Li, Xuxin Cheng, Tianshu Huang, Shiqi Yang, Ri-Zhao Qiu, and Xiaolong Wang.
\newblock {AMO}: Adaptive motion optimization for hyper-dexterous humanoid whole-body control.
\newblock In \emph{Robotics: Science and Systems}, 2025.
\newblock \doi{10.15607/RSS.2025.XXI.061}.

\bibitem[Li et~al.(2026{\natexlab{b}})Li, Zhang, Luo, Yang, Wang, Han, Yu, Gao, Xue, Zhu, Shen, and Xu]{lingbot-va2026}
Lin Li, Qihang Zhang, Yiming Luo, Shuai Yang, Ruilin Wang, Fei Han, Mingrui Yu, Zelin Gao, Nan Xue, Xing Zhu, Yujun Shen, and Yinghao Xu.
\newblock Causal world modeling for robot control.
\newblock \emph{arXiv preprint arXiv:2601.21998}, 2026{\natexlab{b}}.

\bibitem[Lipman et~al.(2023)Lipman, Chen, Ben-Hamu, Nickel, and Le]{lipman2023flow}
Yaron Lipman, Ricky T.~Q. Chen, Heli Ben-Hamu, Maximilian Nickel, and Matthew Le.
\newblock Flow matching for generative modeling.
\newblock In \emph{The Eleventh International Conference on Learning Representations}, 2023.
\newblock URL \url{https://openreview.net/forum?id=PqvMRDCJT9t}.

\bibitem[Luo et~al.(2026{\natexlab{a}})Luo, Zhang, Feng, Zheng, Xu, Xu, Xi, Fu, and Lu]{luo2026being}
Hao Luo, Wanpeng Zhang, Yicheng Feng, Sipeng Zheng, Haiweng Xu, Chaoyi Xu, Ziheng Xi, Yuhui Fu, and Zongqing Lu.
\newblock Being-{H0.7}: A latent world-action model from egocentric videos.
\newblock \emph{arXiv preprint arXiv:2605.00078}, 2026{\natexlab{a}}.

\bibitem[Luo et~al.(2026{\natexlab{b}})Luo, Yuan, Wang, Li, Castañeda, Chen, Cao, Li, Minor, Ben, Park, Sami, Wang, Da, Ding, Hogg, Song, Lim, Jeong, He, Xue, Xiao, Yuen, Kautz, Chang, Iqbal, Fan, and Zhu]{Luo_2026}
Zhengyi Luo, Ye~Yuan, Tingwu Wang, Chenran Li, Fernando Castañeda, Sirui Chen, Zi-Ang Cao, Jiefeng Li, David Minor, Qingwei Ben, Jinhyung Park, David Sami, Zi~Wang, Xingye Da, Runyu Ding, Cyrus Hogg, Lina Song, Edy Lim, Eugene Jeong, Tairan He, Haoru Xue, Wenli Xiao, Simon Yuen, Jan Kautz, Yan Chang, Umar Iqbal, Linxi~“Jim” Fan, and Yuke Zhu.
\newblock {SONIC}: Supersizing motion tracking for natural humanoid whole-body control.
\newblock \emph{Science Robotics}, 11\penalty0 (117), August 2026{\natexlab{b}}.
\newblock ISSN 2470-9476.
\newblock \doi{10.1126/scirobotics.aed4592}.
\newblock URL \url{http://dx.doi.org/10.1126/scirobotics.aed4592}.

\bibitem[Ma et~al.(2026)Ma, Zheng, Wang, Jiang, Cui, Liang, and Yang]{ma2026dit4dit}
Teli Ma, Jia Zheng, Zifan Wang, Chunli Jiang, Andy Cui, Junwei Liang, and Shuo Yang.
\newblock {DiT4DiT}: Jointly modeling video dynamics and actions for generalizable robot control.
\newblock \emph{arXiv preprint arXiv:2603.10448}, 2026.

\bibitem[Nguyen et~al.(2026)Nguyen, Yuan, Wei, Li, Seita, and Wang]{nguyen2026iclr}
Toan Nguyen, Weiduo Yuan, Songlin Wei, Hui Li, Daniel Seita, and Yue Wang.
\newblock {ICLR}: In-context imitation learning with visual reasoning.
\newblock \emph{arXiv preprint arXiv:2603.07530}, 2026.

\bibitem[{NVIDIA} et~al.(2025){NVIDIA}, Agarwal, Ali, Bala, Balaji, Barker, Cai, Chattopadhyay, Chen, Cui, Ding, et~al.]{agarwal2025cosmos}
{NVIDIA}, Niket Agarwal, Arslan Ali, Maciej Bala, Yogesh Balaji, Erik Barker, Tiffany Cai, Prithvijit Chattopadhyay, Yongxin Chen, Yin Cui, Yifan Ding, et~al.
\newblock Cosmos world foundation model platform for physical {AI}.
\newblock \emph{arXiv preprint arXiv:2501.03575}, 2025.

\bibitem[{NVIDIA} et~al.(2026){NVIDIA}, Aditi, Agarwal, Ali, Allen, Antolini, Aubame, Azzolini, Bai, Bala, Balaji, Bapst, et~al.]{nvidia2026cosmos3}
{NVIDIA}, Aditi, Niket Agarwal, Arslan Ali, Jon Allen, Martin Antolini, Adeline Aubame, Alisson Azzolini, Junjie Bai, Maciej Bala, Yogesh Balaji, Josh Bapst, et~al.
\newblock Cosmos 3: Omnimodal world models for physical {AI}.
\newblock \emph{arXiv preprint arXiv:2606.02800}, 2026.

\bibitem[Pertsch et~al.(2025)Pertsch, Stachowicz, Ichter, Driess, Nair, Vuong, Mees, Finn, and Levine]{pertsch2025fast}
Karl Pertsch, Kyle Stachowicz, Brian Ichter, Danny Driess, Suraj Nair, Quan Vuong, Oier Mees, Chelsea Finn, and Sergey Levine.
\newblock {FAST}: Efficient action tokenization for vision-language-action models.
\newblock \emph{arXiv preprint arXiv:2501.09747}, 2025.

\bibitem[{Physical Intelligence}(2025)]{intelligence2025pi_}
{Physical Intelligence}.
\newblock $\pi_{0.5}$: a vision-language-action model with open-world generalization.
\newblock \emph{arXiv preprint arXiv:2504.16054}, 2025.

\bibitem[{Physical Intelligence}(2026)]{intelligence2026pi}
{Physical Intelligence}.
\newblock $\pi_{0.7}$: A steerable generalist robotic foundation model with emergent capabilities.
\newblock \emph{arXiv preprint arXiv:2604.15483}, 2026.

\bibitem[Punamiya et~al.(2026)Punamiya, Kareer, Liu, Citron, Qiu, Cai, Gavryushin, Chen, Liconti, Zhu, et~al.]{punamiya2026egoverse}
Ryan Punamiya, Simar Kareer, Zeyi Liu, Josh Citron, Ri-Zhao Qiu, Xiongyi Cai, Alexey Gavryushin, Jiaqi Chen, Davide Liconti, Lawrence~Y Zhu, et~al.
\newblock {EgoVerse}: An egocentric human dataset for robot learning from around the world.
\newblock \emph{arXiv preprint arXiv:2604.07607}, 2026.

\bibitem[Song et~al.(2023)Song, Vahdat, Mardani, and Kautz]{song2023pseudoinverse}
Jiaming Song, Arash Vahdat, Morteza Mardani, and Jan Kautz.
\newblock Pseudoinverse-guided diffusion models for inverse problems.
\newblock In \emph{International conference on learning representations}, 2023.

\bibitem[{Unitree Robotics}(2026)]{unitree2026unifolmwbt}
{Unitree Robotics}.
\newblock {UnifoLM-WBT-Dataset}.
\newblock \url{https://huggingface.co/collections/unitreerobotics/unifolm-wbt-dataset}, 2026.
\newblock Humanoid whole-body teleoperation dataset.

\bibitem[{Wan Team} et~al.(2025){Wan Team}, Wang, Ai, Wen, Mao, Xie, Chen, Yu, Zhao, Yang, et~al.]{wan2025wan}
{Wan Team}, Ang Wang, Baole Ai, Bin Wen, Chaojie Mao, Chen-Wei Xie, Di~Chen, Feiwu Yu, Haiming Zhao, Jianxiao Yang, et~al.
\newblock {Wan}: Open and advanced large-scale video generative models.
\newblock \emph{arXiv preprint arXiv:2503.20314}, 2025.

\bibitem[Wang et~al.(2023)Wang, Chen, Ling, Xie, and Song]{wang2023panodiff}
Jionghao Wang, Ziyu Chen, Jun Ling, Rong Xie, and Li~Song.
\newblock 360-degree panorama generation from few unregistered {NFoV} images.
\newblock In \emph{Proceedings of the ACM International Conference on Multimedia}, 2023.

\bibitem[Wang et~al.(2025)Wang, Lin, Liu, Xu, Dou, Long, Guo, Komura, Wang, and Li]{wang2025pdt}
Jionghao Wang, Cheng Lin, Yuan Liu, Rui Xu, Zhiyang Dou, Xiao-Xiao Long, Hao-Xiang Guo, Taku Komura, Wenping Wang, and Xin Li.
\newblock {PDT}: Point distribution transformation with diffusion models.
\newblock In \emph{ACM SIGGRAPH}, 2025.

\bibitem[Wei et~al.(2026{\natexlab{a}})Wei, Jing, Li, Zhao, Mao, Ni, He, Zang, Liu, Kang, Liu, Yuan, Pavone, Huang, and Wang]{psi0}
Songlin Wei, Hongyi Jing, Boqian Li, Zhenyu Zhao, Jiageng Mao, Zhenhao Ni, Sicheng He, Sheng Zang, Xiawei Liu, Kaidi Kang, Jie Liu, Weiduo Yuan, Marco Pavone, Di~Huang, and Yue Wang.
\newblock {$\Psi_0$}: An open foundation model towards universal humanoid loco-manipulation.
\newblock In \emph{Proceedings of Robotics: Science and Systems}, Sydney, Australia, July 2026{\natexlab{a}}.
\newblock \doi{10.15607/RSS.2026.XXII.021}.

\bibitem[Wei et~al.(2026{\natexlab{b}})Wei, Ni, Liu, Zhao, Ye, Jing, Xia, Liu, Leong, Heng, et~al.]{wei2026simple}
Songlin Wei, Zhenhao Ni, Jie Liu, Zhenyu Zhao, Junjie Ye, Hongyi Jing, Junkai Xia, Xiawei Liu, Michael Leong, Liang Heng, et~al.
\newblock Simple: Simulation-based policy learning and evaluation for humanoid loco-manipulation.
\newblock \emph{arXiv preprint arXiv:2606.08278}, 2026{\natexlab{b}}.

\bibitem[Wu et~al.(2024)Wu, Jing, Cheang, Chen, Xu, Li, Liu, Li, and Kong]{wu2024gr1}
Hongtao Wu, Ya~Jing, Chilam Cheang, Guangzeng Chen, Jiafeng Xu, Xinghang Li, Minghuan Liu, Hang Li, and Tao Kong.
\newblock Unleashing large-scale video generative pre-training for visual robot manipulation.
\newblock In \emph{International Conference on Learning Representations}, 2024.

\bibitem[Yang et~al.(2026)Yang, He, Jing, Yang, Liu, Zou, and Wang]{yang2026fastsam3dbody}
Timing Yang, Sicheng He, Hongyi Jing, Jiawei Yang, Zhijian Liu, Chuhang Zou, and Yue Wang.
\newblock Fast sam 3d body: Accelerating sam 3d body for real-time full-body human mesh recovery, 2026.
\newblock URL \url{https://arxiv.org/abs/2603.15603}.

\bibitem[Ye et~al.(2026)Ye, Ge, Zheng, Gao, Yu, Kurian, Indupuru, Tan, Zhu, Xiang, et~al.]{dreamzero}
Seonghyeon Ye, Yunhao Ge, Kaiyuan Zheng, Shenyuan Gao, Sihyun Yu, George Kurian, Suneel Indupuru, You~Liang Tan, Chuning Zhu, Jiannan Xiang, et~al.
\newblock World action models are zero-shot policies.
\newblock \emph{arXiv preprint arXiv:2602.15922}, 2026.

\bibitem[Yuan et~al.(2026)Yuan, Yuan, Liu, Wang, Heng, Zhao, and Wang]{yuan2026spatialumidream}
Weiduo Yuan, Ze~Yuan, Sihan Liu, Jionghao Wang, Liang Heng, Zhenyu Zhao, and Yue Wang.
\newblock Spatial-{UMI}-dream: Scaling world action models with metric geometry for {UMI} manipulation.
\newblock \emph{arXiv preprint arXiv:2611.07229}, 2026.

\bibitem[Ze et~al.(2025)Ze, Zhao, Wang, Kanazawa, Duan, Abbeel, Shi, Wu, and Liu]{ze2025twist2scalableportableholistic}
Yanjie Ze, Siheng Zhao, Weizhuo Wang, Angjoo Kanazawa, Rocky Duan, Pieter Abbeel, Guanya Shi, Jiajun Wu, and C.~Karen Liu.
\newblock {TWIST2}: Scalable, portable, and holistic humanoid data collection system, 2025.
\newblock URL \url{https://arxiv.org/abs/2511.02832}.

\bibitem[Zhang et~al.(2025{\natexlab{a}})Zhang, Wang, Wang, Li, Liu, Wei, Wang, Zhang, and Wang]{ZhangJ-RSS-25}
Jiazhao Zhang, Kunyu Wang, Shaoan Wang, Minghan Li, Haoran Liu, Songlin Wei, Zhongyuan Wang, Zhizheng Zhang, and He~Wang.
\newblock {Uni-NaVid: A Video-based Vision-Language-Action Model for Unifying Embodied Navigation Tasks}.
\newblock In \emph{Proceedings of Robotics: Science and Systems}, Los Angeles, CA, USA, June 2025{\natexlab{a}}.
\newblock \doi{10.15607/RSS.2025.XXI.013}.

\bibitem[Zhang et~al.(2025{\natexlab{b}})Zhang, Chen, Liu, Wang, Yu, Shen, Yang, Wang, and Li]{zhang2025spgen}
Jingdong Zhang, Weikai Chen, Yuan Liu, Jionghao Wang, Zhengming Yu, Zhuowen Shen, Bo~Yang, Wenping Wang, and Xin Li.
\newblock {SPGen}: Spherical projection as consistent and flexible representation for single image {3D} shape generation.
\newblock In \emph{ACM SIGGRAPH Asia}, 2025{\natexlab{b}}.

\bibitem[Zhao et~al.(2025)Zhao, Jing, Liu, Mao, Jha, Yang, Xue, Zakharov, Guizilini, and Wang]{zhao2025humanoideveryday}
Zhenyu Zhao, Hongyi Jing, Xiawei Liu, Jiageng Mao, Abha Jha, Hanwen Yang, Rong Xue, Sergey Zakharov, Vitor Guizilini, and Yue Wang.
\newblock {Humanoid Everyday}: A comprehensive robotic dataset for open-world humanoid manipulation.
\newblock \emph{arXiv preprint arXiv:2510.08807}, 2025.

\bibitem[Zhou et~al.(2025)Zhou, Xu, Tie, Chen, Zhang, Chu, Zhou, and Sun]{zhou2025liberopro}
Xueyang Zhou, Yangming Xu, Guiyao Tie, Yongchao Chen, Guowen Zhang, Duanfeng Chu, Pan Zhou, and Lichao Sun.
\newblock {LIBERO-PRO}: Towards robust and fair evaluation of vision-language-action models beyond memorization.
\newblock \emph{arXiv preprint arXiv:2510.03827}, 2025.

\bibitem[Zitkovich et~al.(2023)Zitkovich, Yu, Xu, Xu, Xiao, Xia, Wu, Wohlhart, et~al.]{zitkovich2023rt2}
Brianna Zitkovich, Tianhe Yu, Sichun Xu, Peng Xu, Ted Xiao, Fei Xia, Jialin Wu, Paul Wohlhart, et~al.
\newblock {RT-2}: Vision-language-action models transfer web knowledge to robotic control.
\newblock In \emph{Conference on Robot Learning}, pp.\  2165--2183, 2023.
\newblock URL \url{https://proceedings.mlr.press/v229/zitkovich23a.html}.

\end{thebibliography}
\bibliographystyle{iclr2027_conference}

\clearpage
\appendix
\section{Environment Setups}
\label{sec:env}\label{app:env}

All experiments run on the hardware described in Sec.~\ref{sec:exp_implementation}.
This section describes the scene of each task and how the generalization settings
change it.

\subsection{Tabletop pick-and-place.}
\begin{figure}[h]
  \centering
  \setlength{\fboxsep}{0pt}
  \newlength{\hh}\setlength{\hh}{0.669in}
  \newlength{\gp}\setlength{\gp}{2pt}
  \includegraphics[height=\dimexpr 2\hh+\gp\relax]{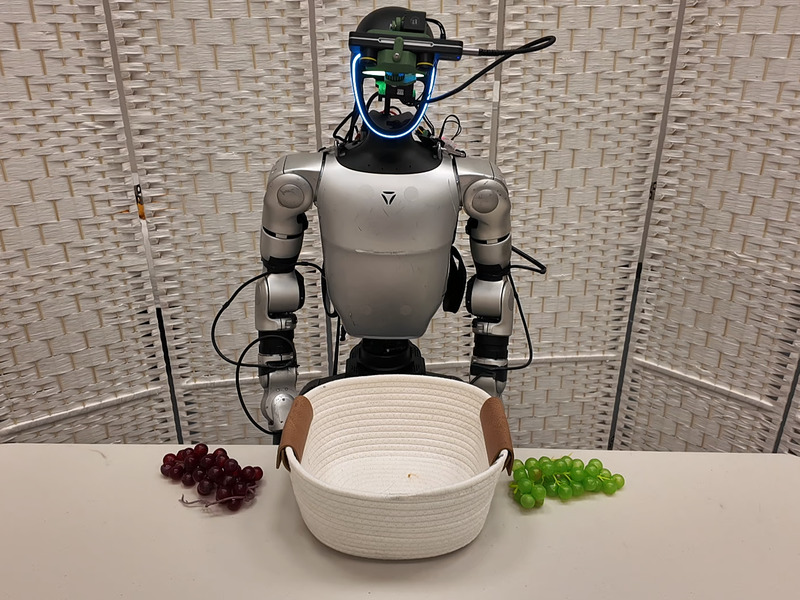}\hspace{4pt}%
  \begin{minipage}[b]{\dimexpr 3\hh*16/9+2\gp\relax}\offinterlineskip
    \includegraphics[height=\hh]{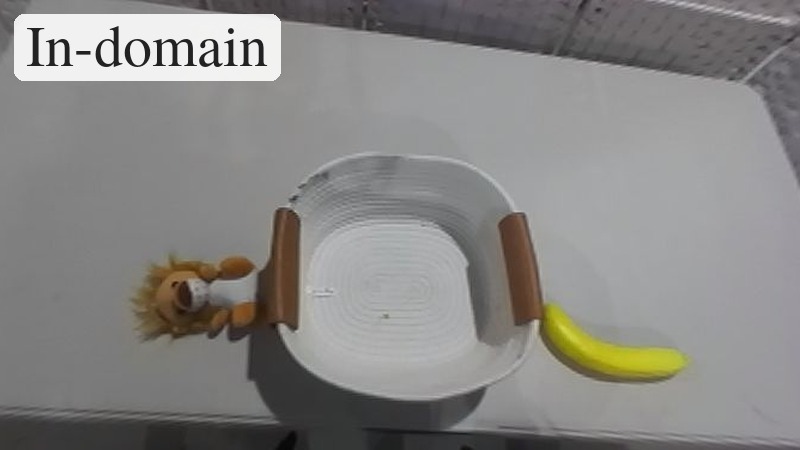}\hspace{\gp}%
    \includegraphics[height=\hh]{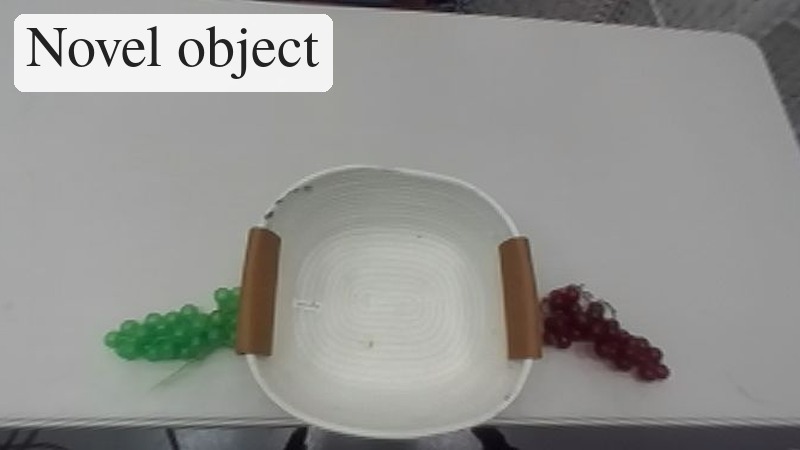}\hspace{\gp}%
    \includegraphics[height=\hh]{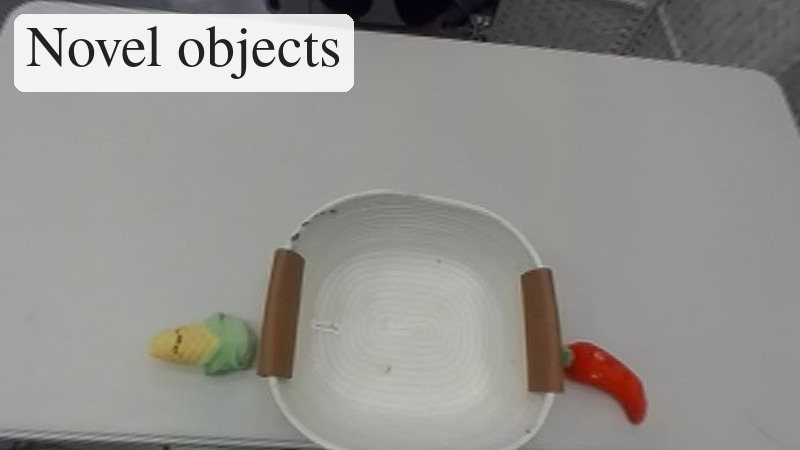}\par\vspace{\gp}
    \includegraphics[height=\hh]{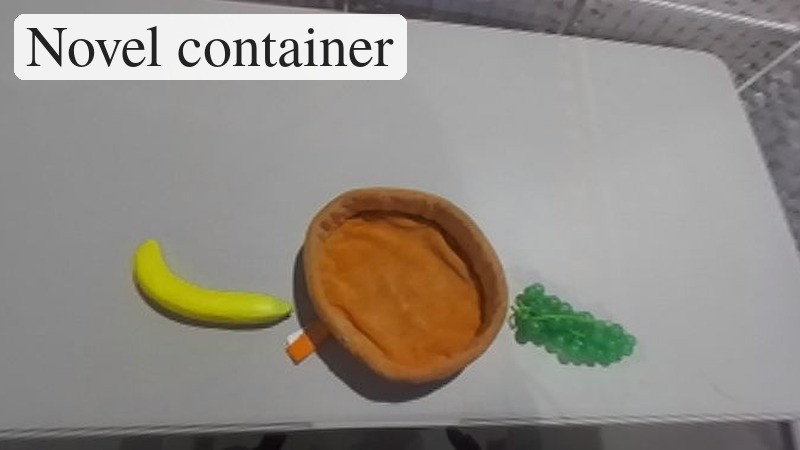}\hspace{\gp}%
    \includegraphics[height=\hh]{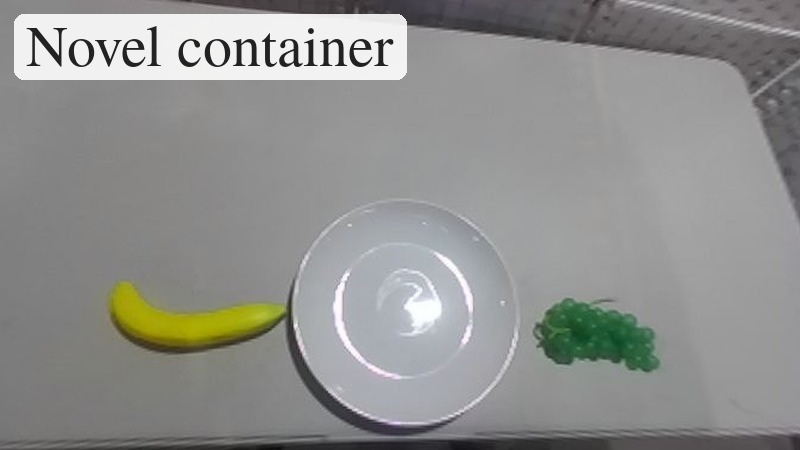}\hspace{\gp}%
    \includegraphics[height=\hh]{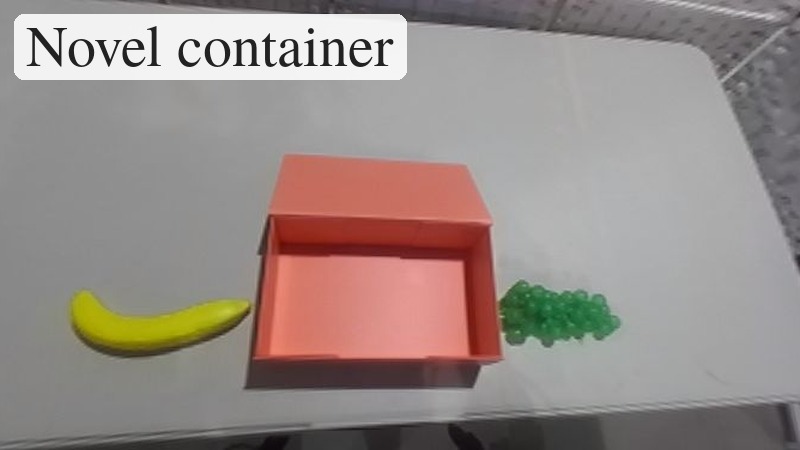}\par
  \end{minipage}
  \caption{\textbf{Tabletop pick-and-place.} Left: third-person view. Right: the robot's head
  camera at the start of an episode, in the in-domain setting and with novel objects or
  containers.}
  \label{fig:setup_tabletop}
\end{figure}

The robot stands at a table with one object on its left, one on its right and a
container between them (Fig.~\ref{fig:setup_tabletop}). The instruction names the
object to put into the container, or the order in which to put both. The in-domain
objects are a banana, a coffee can, a green apple, green grapes, a plum, a water bottle
and a yellow toy lion, and the in-domain container is a white basket. The novel-object
setting uses purple grapes, a red pepper, yellow corn and a bottle of iced tea; the
novel-container setting uses a pink box, an orange plate and a white plate. Neither
appears in the demonstrations of this task.

\subsection{Whole-body pick-and-place.}
\begin{figure}[h]
  \centering
  \setlength{\gp}{2pt}%
  \setlength{\hh}{\dimexpr(\linewidth-4pt-\gp*3562/1000)*1000/8457\relax}%
  \includegraphics[height=\dimexpr 2\hh+\gp\relax]{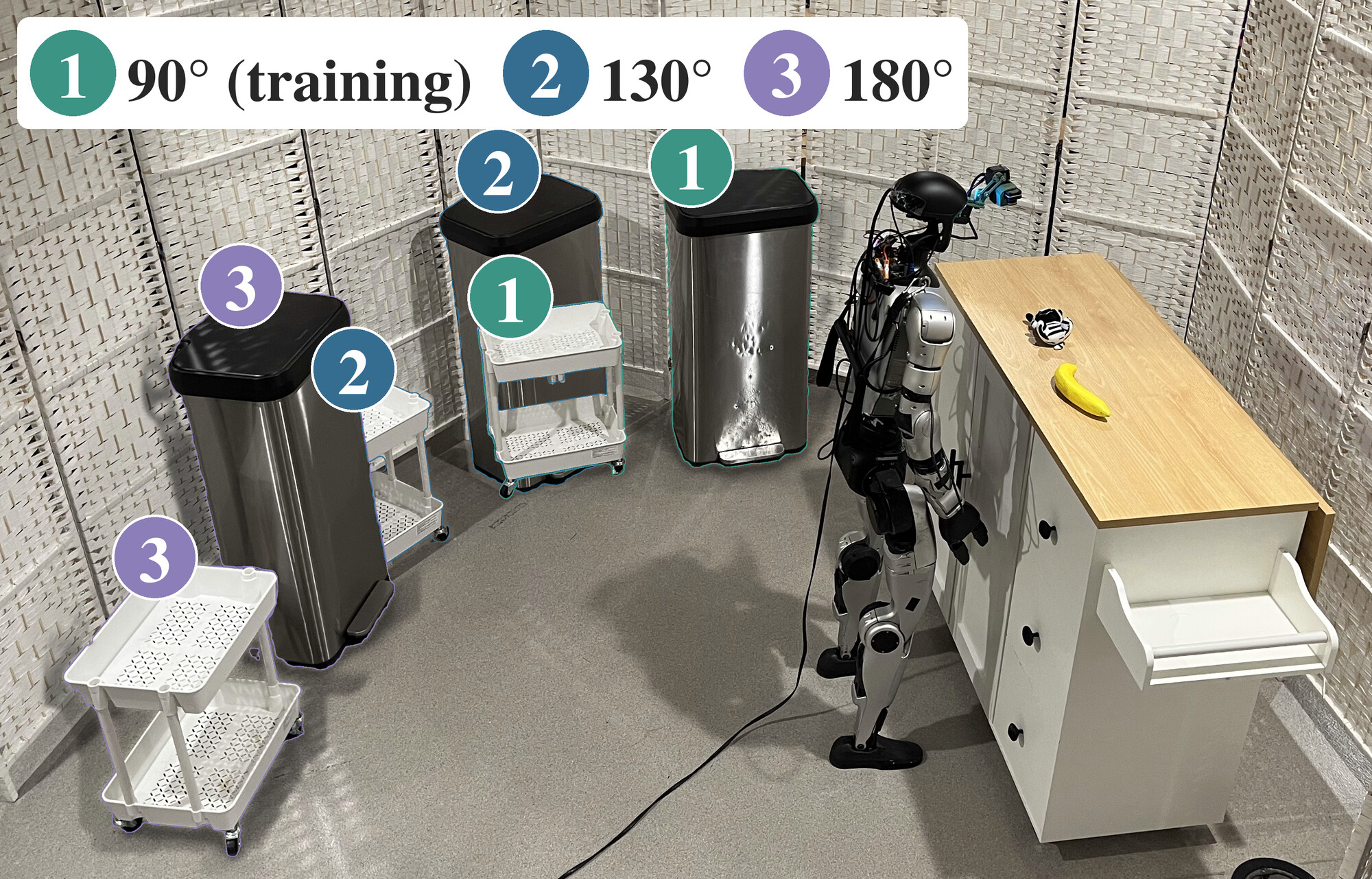}\hspace{4pt}%
  \begin{minipage}[b]{\dimexpr 3\hh*16/9+2\gp\relax}\offinterlineskip
    \includegraphics[height=\hh]{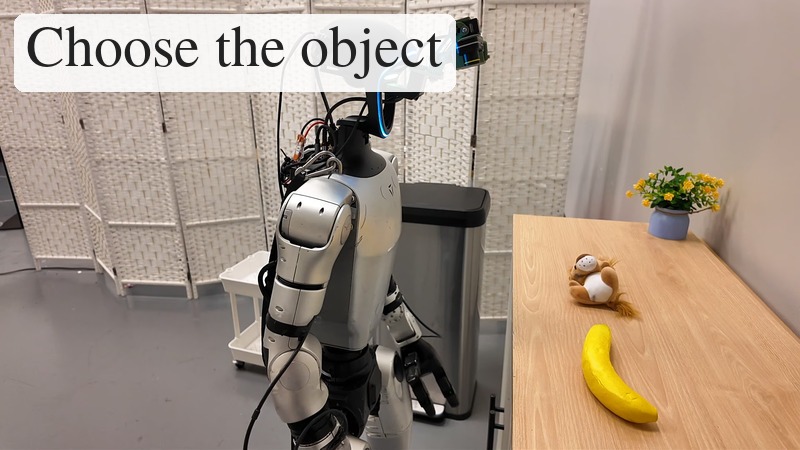}\hspace{\gp}%
    \includegraphics[height=\hh]{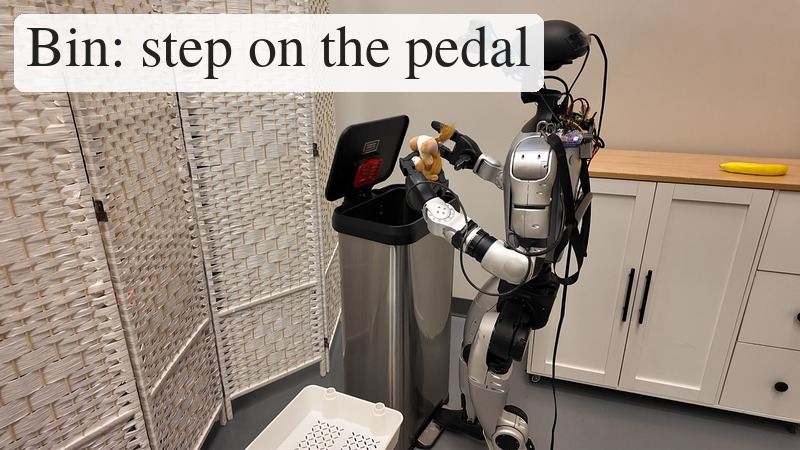}\hspace{\gp}%
    \includegraphics[height=\hh]{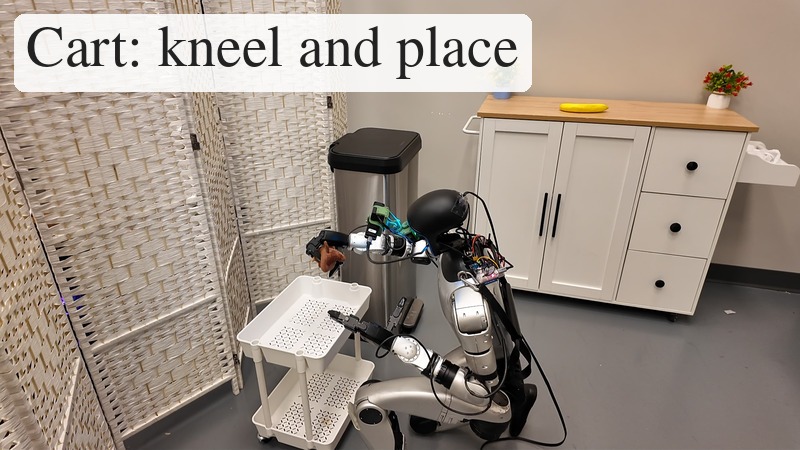}\par\vspace{\gp}
    \includegraphics[height=\hh]{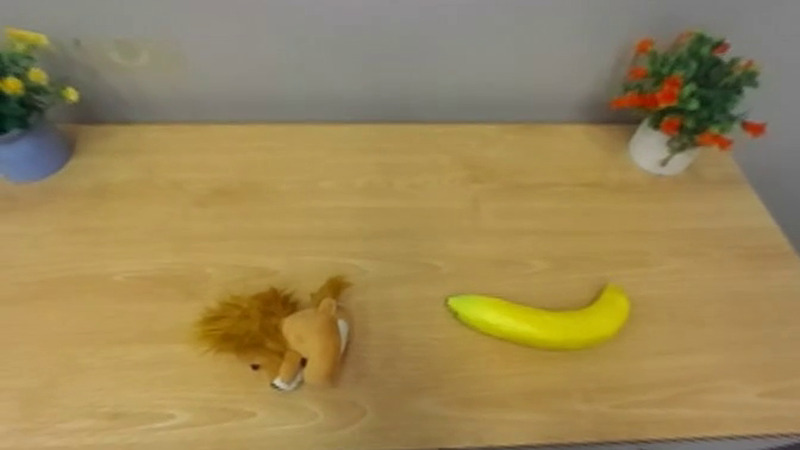}\hspace{\gp}%
    \includegraphics[height=\hh]{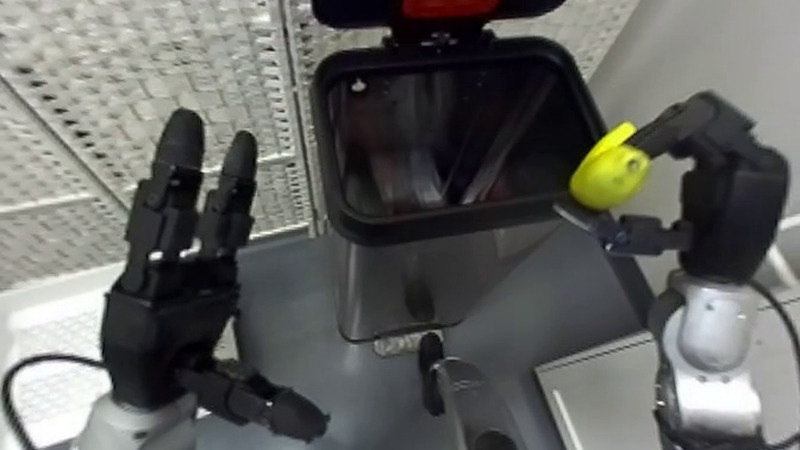}\hspace{\gp}%
    \includegraphics[height=\hh]{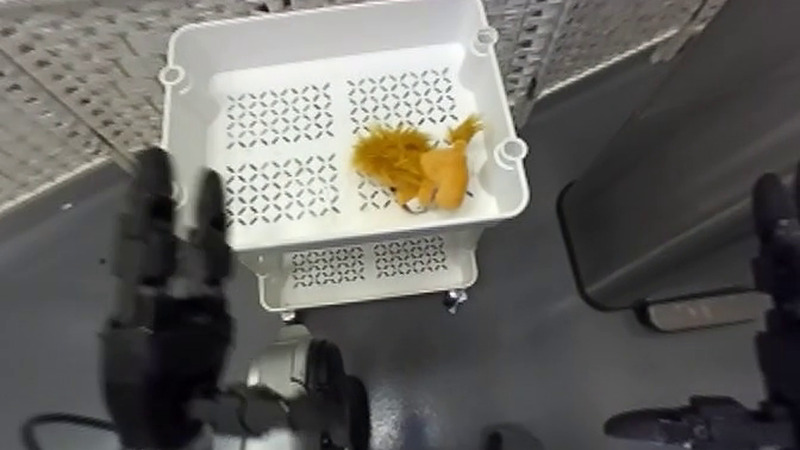}\par
  \end{minipage}
  \caption{\textbf{Whole-body pick-and-place.} Left: the scene, with the kitchen island in front of
  the robot and the trash bin and the cart behind it; the three placements of the bin and
  the cart were photographed from the same viewpoint and composited into one image, and the
  legend gives how far the robot turns to face them ($90^\circ$ is the training layout).
  Right: the two choices of the task from a third-person view (top) and from the robot's
  head camera in a demonstration (bottom).}
  \label{fig:setup_trash_cart}
\end{figure}

The robot stands at one end of a kitchen island that holds the objects. Behind it
stand a trash bin with a foot pedal and a low two-tier cart. The instruction sets two
choices: which object to take from the island, and where to bring it
(Fig.~\ref{fig:setup_trash_cart}). Throwing the object means turning, walking to the
bin and stepping on the pedal to open the lid; placing it on the cart means walking to
the cart and kneeling on one knee. The in-domain objects are those of the tabletop
task. The novel-object setting uses purple grapes, yellow corn, a red pepper and three
toys (a grey hippo, a zebra and a brown monkey). In training, the bin and the cart stand so that the robot turns left by about
$90^\circ$ to face them. The novel-layout setting moves them so that the robot has to
turn by about $130^\circ$ or $180^\circ$ (Fig.~\ref{fig:setup_trash_cart}, left), or swaps
their places.

\subsection{Long-horizon household routine.}
\begin{figure}[!htb]
  \centering
  \includegraphics[width=\linewidth]{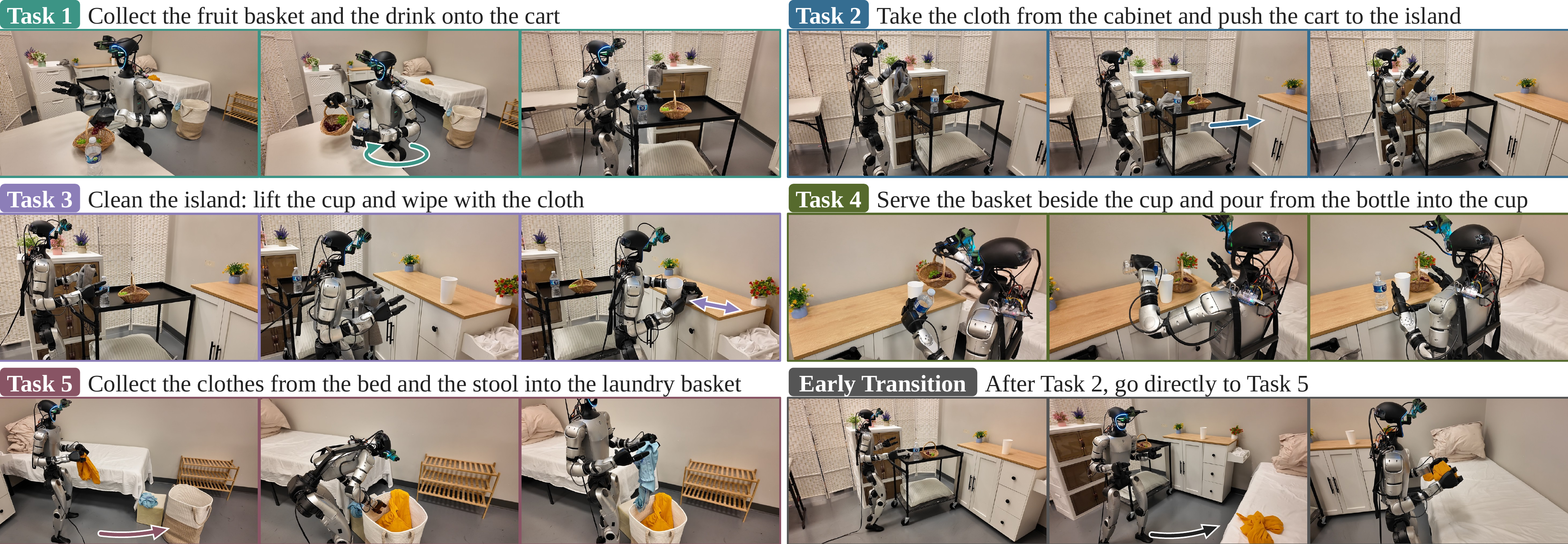}
  \caption{\textbf{Long-horizon household routine.} The five tasks and the
  direct Task~2-to-Task~5 transition, each shown in three third-person frames.
  Arrows mark motions that a single frame does not show.}
  \label{fig:setup_long}
\end{figure}

Five tasks take place in one room (Fig.~\ref{fig:setup_long}): a white folding table with a
fruit basket and a bottle, a black two-tier cart, a storage cabinet, a kitchen island,
and a bed next to a laundry basket. The robot brings the fruit basket and the bottle
from the folding table to the cart (Task~1), takes a cloth from the cabinet and pushes
the cart to the island (Task~2), cleans the island (Task~3), serves the basket and the
drink beside the cup on the island (Task~4), and puts the clothes from the bed and a
stool into the laundry basket (Task~5). Fig.~\ref{fig:tasks}c shows the room
from above, and Fig.~\ref{fig:setup_long} shows each task in three frames. In the
direct Task~2-to-Task~5 transition, the robot skips the cleaning and serving
tasks. Figure~\ref{fig:task_steering} in Sec.~\ref{sec:exp_long_horizon} compares
this transition with the continuation to Task~3.

\section{Subtask Predictor}
\label{app:hlp}

\paragraph{Data and annotation.}
The subtask predictor is trained on 72 hours of humanoid demonstrations (11{,}810
episodes) with 36{,}570 annotated subtasks, about 7\,s each on average. About 25 hours
are annotated by hand: we mark the subtask boundaries of Humanoid
Everyday~\citep{zhao2025humanoideveryday} and of our own teleoperation data. The remaining 47 hours are annotated automatically: a vision-language model coarsely locates each subtask boundary, and the robot's joint trajectories pin it to the frame where the subtask ends.

\paragraph{Training.}
A frame within 0.7\,s before the annotated end of a subtask is labeled \texttt{switch},
with the prompt of the next subtask; every other frame is labeled \texttt{continue}.
We fine-tune Qwen3-VL-4B-Instruct~\citep{bai2025qwen3vl} with the vision encoder
frozen, using the next-token loss, AdamW, bf16 and a global batch of 256, for
8{,}000 steps (learning rate $2\times10^{-5}$) on the full mixture. During training, instructions are paraphrased and the list of
earlier subtasks is dropped at random.

\section{World Model Training}
\label{app:data}

The world model starts from Cosmos3-Nano~\citep{nvidia2026cosmos3}, a diffusion-based conditional
generator~\citep{wan2025wan, wang2023panodiff, wang2025pdt, zhang2025spgen, li2026ditar}. It is first trained
for 130k steps (global batch 1{,}024) on about 1.75k hours of human egocentric video,
from EgoDex~\citep{hoque2026egodex} (about 700\,h) and EgoVerse~\citep{punamiya2026egoverse}
(about 1{,}050\,h). It
is then fine-tuned for 5{,}000 steps (global batch 512, learning rate
$1.4\times10^{-5}$) on about 60 hours of humanoid data: UnifoLM~\citep{unitree2026unifolmwbt}
(about 44\,h), the $\Psi_0$ data and our own teleoperation. The canvas is $448\times256$. The time delta is drawn from three
bins (0.8, 1.6 and 3.2\,s, sampled with weights 0.5, 0.3 and 0.2) and then redrawn
uniformly within its bin, so that the model sees every $\Delta t$ between 0.8 and
4.0\,s. A future target never crosses the end of the current subtask.
The caption is structured and states the embodiment, the camera, the task or subtask
text, and $\Delta t$ in seconds.

\section{SONIC Token Conversion}
\label{app:sonic}

SONIC~\citep{Luo_2026} encodes whole-body motion into a shared token space. Its
encoder maps either a human SMPL motion sequence or a sequence of G1 joint
states to the same motion tokens, which its control policy decodes into
joint-position targets. We use the G1 v1.1 encoder to convert the whole-body
motions of existing humanoid datasets into SONIC tokens offline. How we apply
it depends on the controller with which each dataset was recorded.

\paragraph{Datasets recorded with decoupled controllers.}
In Humanoid Everyday~\citep{zhao2025humanoideveryday} and the real-robot
dataset of $\Psi_0$~\citep{psi0}, the lower body is driven by a decoupled
locomotion controller, so the robot walks with a stepping gait rather than a
natural, human-like gait. SONIC has not seen this gait during training: when we
encode the recorded states directly and replay the resulting tokens in
simulation, the robot shuffles in place instead of walking. We therefore
resynthesize the lower-body motion. SONIC also provides a motion generator that
produces natural walking and turning from velocity and heading commands. We
feed it the velocity and turning commands recorded in the original data to
synthesize the lower-body motion, overwrite the upper body with the recorded
joint positions, and encode the combined sequence into SONIC tokens.

\paragraph{Datasets recorded with whole-body controllers.}
UnifoLM-WBT~\citep{unitree2026unifolmwbt} is recorded with a whole-body
controller whose walking gait is already natural. We therefore encode its state
sequences into SONIC tokens directly, and the resulting tokens walk correctly
when replayed in simulation.

\paragraph{Hand retargeting and validation.}
The datasets use different dexterous hands, which we retarget to the
three-finger Dex3-1 hands of our G1. After conversion, we sample episodes from
every task and replay their tokens in simulation to verify that the converted
motions are executed correctly. This yields close to 100 hours of real-robot
data in the SONIC token space.

\section{Deployment}
\label{app:deploy}

\ours{} runs on two RTX~5090 GPUs, one for the planner and the subtask predictor and one for the
world model. The
subtask predictor is queried once per second and the world model every 0.8\,s, with
$\Delta t = 2.4$\,s. The world model samples with 8 steps, classifier-free guidance 3 and flow
shift 3, with FP8 weights, \texttt{torch.compile} and CUDA graphs, and takes about
0.3\,s per image (Table~\ref{tab:wm_speed}). Compared with 20-step sampling in bf16 at the
same guidance and flow shift, this changes PSNR and LPIPS on the validation queries of
Table~\ref{tab:wm_quality} by less than 0.1\,dB and 0.002.
The planner always uses the most recent
future image, and its action chunks are executed with real-time
chunking~\citep{black2026real}.

\section{Real-Time Chunking}
\label{app:rtc}

We execute action chunks with the inference-time RTC scheme of
\citet{black2026real}, which casts the generation of a new chunk as an
inpainting problem conditioned on the chunk currently being executed.
Let $H$ denote the prediction horizon, $d$ the inference delay (the number of actions from the previous chunk $\mathbf{Y}$ that will be executed before the new chunk becomes available), and $s$ the execution horizon, i.e., the number of steps between consecutive inference starts. 
Following Eq. (5) of \cite{black2026real}, a per-timestep guidance weight $\mathbf{W}$ is constructed that is $1$ on the frozen prefix $i<d$, decays over the overlap region $d\le i<H-s$ according to an exponentially decaying schedule, and is $0$ on the free region $i\ge H-s$.
At each of the $N$ Euler steps of the flow-matching sampler, the action head predicts the velocity $\mathbf{v}_\theta(\mathbf{A}^\tau,\tau)$ from the noisy chunk $\mathbf{A}^\tau$, and the corresponding clean-sample estimate is obtained by $\hat{\mathbf{A}}^0=\mathbf{A}^\tau-\tau \mathbf{v}_\theta$.
The inpainting constraint is enforced through a pseudo-inverse guidance~\citep{song2023pseudoinverse}.
The masked residual
  $\mathbf{e}=\mathbf{W}\odot(\mathbf{Y}-\hat{\mathbf{A}}^0)$ is back-propagated through $\hat{\mathbf{A}}^0$ with respect to $\mathbf{A}^\tau$ to yield the guidance term $\mathbf{g}=(\partial\hat{\mathbf{A}}^0/\partial\mathbf{A}^\tau)^{\top}\mathbf{e}$. 
Rather than using a fixed guidance weight, we empirically normalize the correction by its own magnitude, 
  $\mathbf{v}\leftarrow\mathbf{v}_\theta-\alpha\frac{|\mathbf{e}|}{\tau|\mathbf{g}|}\mathbf{g}$ with $\alpha=0.9$, so that the strength of the guidance is tied to the size of the residual and is well-behaved across noise levels.
To achieve stable guidance,  
  the correction is disabled at $\tau=1$, where the sample is still pure noise and carries no information to guide. 

\section{Predictor Ablations}
\label{app:ablation}

\paragraph{Future Image Inference speed.}
The single latent chunk keeps each prediction cheap. Table~\ref{tab:wm_speed}
measures the latency of the image world model under the deployed inference
setting (8 sampling steps with classifier-free guidance, FP8 weights,
\texttt{torch.compile} with CUDA graphs, cached text features after the first
step, batch size one, $448\times256$ canvas) while the length of the generated
clip grows from our design, a five-frame clip with a single generated latent frame (two latent
frames with the current image), to 25
latent frames (a 97-frame clip, the length of a typical video clip). On the
RTX~5090 used at deployment, the generator is already compute-bound at our clip length, and its latency grows roughly linearly with the clip length: the 97-frame
clip takes $14\times$ longer than our five-frame clip (4.25\,s vs.\ 0.30\,s). The
latter is consistent with the median latency of 0.31\,s logged during our
real-robot experiments.

\begin{table}[h]
  \centering
  \small
  \caption{Latency of the image world model on the RTX~5090 used at deployment, under
  the deployed inference setting, for generated clips of different lengths. Generation
  time covers the 8 denoising steps and VAE decoding; the per-step time excludes the
  first step. Medians of 10 queries after 3 warm-up queries.}
  \label{tab:wm_speed}
  \begin{tabular}{@{}ccc@{}}
    \toprule
    Latent frames & Generation time (ms) & Time per denoising step (ms) \\
    \midrule
    2 (ours) & 298 & 21.6 \\
    4 & 595 & 40.2 \\
    8 & 1148 & 72.8 \\
    13 & 2012 & 134.6 \\
    25 & 4254 & 303.8 \\
    \bottomrule
  \end{tabular}
\end{table}

\paragraph{Future-image quality.}
We compare the image world model with an ablation of its time conditioning and with
two general-purpose generators (Table~\ref{tab:wm_quality}). All models are queried
on the same 268 frames of our validation set at nine horizons from 0.8 to 4.0\,s,
2{,}412 queries per model, and each generated image is compared with the real frame
at $t+\Delta t$. Absolute scores are low for every model: the head camera
moves with the robot and the future is uncertain, so pixel metrics against a single
recorded future are strict, and we use them only to compare models on the same
queries. Giving the time delta through both the caption and the frame rate of the
clip improves over the caption alone (PSNR $+0.45$\,dB, 95\% CI $[0.36, 0.54]$;
LPIPS $-0.018$, CI $[-0.024, -0.013]$; paired bootstrap over frames). Cosmos3-Nano and
BAGEL~\citep{deng2025bagel}, used as released without training on our data, fall
behind by 1.5--2\,dB PSNR, and they render about the same moment for every requested
$\Delta t$.

\begin{table}[h]
  \centering
  \small
  \caption{Quality of predicted future images on our validation set (268 frames, each
  at nine horizons; 2{,}412 queries per model), measured against the real frame at
  $t+\Delta t$.}
  \label{tab:wm_quality}
  \begin{tabular}{@{}lcccc@{}}
    \toprule
    Model & Trained on our data & Steps & PSNR $\uparrow$ & LPIPS $\downarrow$ \\
    \midrule
    Ours (time in caption and frame rate) & \checkmark & 20 & \textbf{13.26} & \textbf{0.488} \\
    Ours, time in caption only            & \checkmark & 20 & 12.81 & 0.506 \\
    Cosmos3-Nano, two latent frames       & --         & 20 & 11.76 & 0.598 \\
    Cosmos3-Nano, 97-frame clip           & --         & 20 & 11.47 & 0.605 \\
    BAGEL-7B-MoT (image editing)          & --         & 50 & 11.23 & 0.615 \\
    \bottomrule
  \end{tabular}
\end{table}

\paragraph{Subtask Prediction with Large LLMs.}
We compare $\mathcal{H}_\phi$ with three state-of-the-art LLM models used without any training:
Gemini Robotics-ER~2, GPT-6 Astra and Claude Fable~5.1. They were queried in September
2026 as \texttt{gemini-robotics-er-2-preview} through the Gemini API, as
\texttt{gpt-6-astra} through the Codex command-line tool at medium reasoning effort, and
as \texttt{claude-fable-5-1} through the Claude Code command-line tool, with tools
disabled. Each model answers each query once with its default settings; $\mathcal{H}_\phi$
decodes greedily. We use 200 episodes of the predictor's validation set,
drawn at random in proportion to their data source: 159 from Humanoid
Everyday and 41 from the $\Psi_0$ task data and our own in-house data, with 488 annotated
subtask boundaries in total. The recorded head-camera video of each episode is replayed
at one query per second. At every query, a model sees the current frame, the task
instruction and the subtasks it has started so far, and answers whether to continue the
current subtask or switch, together with the prompt of the next subtask. A switch adds
that subtask to the model's memory, so its own mistakes carry over, but the video does
not react to its answers. The three prompted models receive the same prompt. It carries
the same information as the input of $\mathcal{H}_\phi$ and adds one sentence on what a
subtask is (a short step of a few seconds, written as an imperative phrase) with four
example prompts. The replay waits for every answer, so latency does not affect the
scores. Each annotated boundary is matched to the first switch between the middle of the
subtask before it and the middle of the subtask after it. A boundary without such a
switch is missed, and any other switch is counted as extra. A boundary is on time if its
switch comes within 1\,s of it. For matched switches, Claude Sonnet~5 judges whether the
new prompt means the same as the annotated one, without knowing which model gave it.
Progress is the share of an episode's annotated subtasks that a model starts in order
and with a correct prompt, up to its first miss or wrong prompt, averaged over episodes.

\begin{table}[h]
  \centering
  \small
  \caption{Subtask prediction on 200 validation episodes (488 annotated subtask
  boundaries), replayed at one query per second. On time: share of boundaries with a
  switch within 1\,s. Missed and extra: numbers of switches. Next subtask: share of
  matched switches whose new prompt is judged correct. 95\% bootstrap intervals over
  episodes are at most $\pm0.07$ for on time, next subtask and progress, and never
  overlap between our predictor and the prompted models. Latency is the median per
  query; for our predictor, it is measured on the robot during our real-robot
  experiments (9{,}537 queries).}
  \label{tab:hlp_bench}
  \begin{tabular}{@{}lcccccc@{}}
    \toprule
    Model & On time $\uparrow$ & Missed $\downarrow$ & Extra $\downarrow$ & Next subtask $\uparrow$ & Progress $\uparrow$ & Latency (s) $\downarrow$ \\
    \midrule
    Ours (Qwen3-VL-4B)          & \textbf{0.56} & \textbf{129} & \textbf{15}  & \textbf{0.94} & \textbf{0.81} & \textbf{0.56} \\
    Gemini Robotics-ER~2        & 0.22          & 239          & 118          & 0.63          & 0.34          & 3.17 \\
    GPT-6 Astra                 & 0.20          & 229          & 126          & 0.57          & 0.37          & 4.90 \\
    Claude Fable~5.1            & 0.18          & 223          & 81           & 0.52          & 0.25          & 2.58 \\
    \bottomrule
  \end{tabular}
\end{table}

Trained on our annotations, $\mathcal{H}_\phi$ does better on these in-domain episodes
(Table~\ref{tab:hlp_bench}). It switches on time at 56\% of the boundaries, compared with
18--22\% for the prompted models, and reaches a progress of 0.81, compared with
0.25--0.37. The prompted models are nevertheless strong. Without any training, they
break each task into sensible subtasks, and 52--63\% of their next-subtask prompts are
judged correct. Most of the gap lies in when to switch and how finely to split. They
often split one annotated subtask into two, for example ``Reach toward the kettle lid''
followed by ``Press the kettle lid down until shut'' where the annotation has ``Close the
kettle lid with the right hand''. They are also slower, with a median latency of 2.6--4.9\,s per query,
compared with 0.56\,s for $\mathcal{H}_\phi$. As these models keep improving, an agentic
planner built on them is a promising direction for future work.

\section{Planner Ablations}
\label{app:planner_ablation}

\begin{figure}[!ht]
  \centering
  \small
  \begin{minipage}[b]{0.6\linewidth}\centering (a) Image type and horizon\end{minipage}\hfill
  \begin{minipage}[b]{0.37\linewidth}\centering (b) Future images during fine-tuning\end{minipage}\\[3pt]
  \begin{minipage}[c]{0.6\linewidth}
    \centering
    \includegraphics[width=\linewidth]{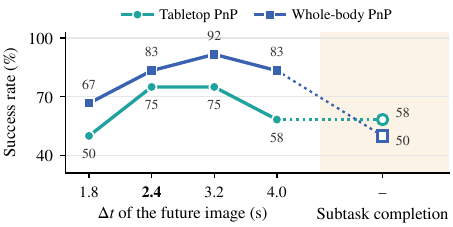}
  \end{minipage}\hfill
  \begin{minipage}[c]{0.37\linewidth}
    \centering
    \setlength{\tabcolsep}{4pt}
    \begin{tabular}{@{}lcc@{}}
      \toprule
      & \multicolumn{2}{c}{Success (\%)} \\
      \cmidrule(l){2-3}
      Future images & Tabletop & Whole-body \\
      \midrule
      Ground truth & 75 & 83 \\
      50/50 mixture & 75 & 83 \\
      Generated & 75 & 58 \\
      \bottomrule
    \end{tabular}
  \end{minipage}
  \caption{Planner ablations on the novel settings of tabletop and whole-body
  PnP (12 trials per task). (a) Future images at different $\Delta t$ and
  images of the completed subtask in its place, with the same planner, predictor
  and controller; $\Delta t = 2.4$\,s (bold) is used in all other experiments.
  (b) Future images used in task fine-tuning; all variants are deployed with
  generated future images. Ground truth is the setting used in all other
  experiments.}
  \label{fig:planner_ablation}
\end{figure}

We further ablate the image given to the planner and the future images used in
task fine-tuning (Fig.~\ref{fig:planner_ablation}). All variants are evaluated
on the novel settings of tabletop and whole-body PnP
(Sec.~\ref{sec:exp_real_world}), with 12 trials per task and the same success
criterion, and are deployed with images generated by the same predictor.

\paragraph{Image type and horizon.}
Fig.~\ref{fig:planner_ablation}a varies the image given to the planner. Future
images at $\Delta t = 2.4$ and 3.2\,s perform best. At 1.8\,s, the future image differs
little from the current view and steers the planner less. At 4.0\,s, tabletop
success drops because the future image lies far ahead of this short task, while
whole-body PnP, whose motions are longer, is barely affected. Shorter tasks thus
favor a smaller $\Delta t$ and tasks with locomotion a larger one, and 2.4\,s
works well on both. We do not test shorter horizons: future images are refreshed every
0.8\,s and take about 0.3\,s to generate, so a smaller $\Delta t$ would place the
future image at or behind the current state when the planner uses it, outside the
1--4\,s range of pre-training. Replacing the future image with an image of the
completed subtask, on which the planner is also fine-tuned, lowers success from
75\% to 58\% on tabletop PnP and from 83\% to 50\% on whole-body PnP. A
completion image shows the end state of a subtask but not how to reach it. In
whole-body PnP with novel layouts, it can show the robot already at a
destination that is not yet in view, whereas the future image shows how the
robot should move in the next few seconds.

\paragraph{Future images during fine-tuning.}
Task fine-tuning uses only ground-truth future images
(Sec.~\ref{sec:method_planner}), while the planner is deployed with generated
ones. Fig.~\ref{fig:planner_ablation}b compares this choice with a 50/50 mixture
of ground-truth and generated images and with generated images only, using the
same data and schedule. Ground truth alone performs as well as the mixture,
since the planner has already seen generated images during pre- and
post-training, and it avoids running the predictor on every new demonstration.
Generated images alone lower whole-body success from 83\% to 58\%: without
ground-truth future images, the supervision for how far and in which direction to move
becomes less precise, which matters most for tasks with locomotion.

\section{Failure Cases Analysis}
\label{app:goal_cases}

Every real-robot rollout logs each subtask decision, each future image together
with the observation it was generated from, and the executed actions. We screened the
logs of all 618 rollouts of \ours{} and its ablations (about 41.5k future images). In about 89\%
of the rollouts, we found none of the problems below. From these
logs we examine when the future image helps the policy and when it misleads it, and
attribute each failure to the first component that went wrong: future-image
prediction, subtask selection, action planning, or execution
(Table~\ref{tab:goal_failures}). Each row of
Figs.~\ref{fig:goal_cases_help}--\ref{fig:goal_cases_b} shows the current view, the
future image generated from it, and the actual view as the subtask is executed.

\newcommand{\goalrow}[2]{%
  \raisebox{0.08\linewidth}{\makebox[1.2em][l]{\small (#2)}}%
  \goalimg{#1_1}\hfill\goalimg{#1_2}\hfill\goalimg{#1_3}}
\newcommand{\goalimg}[1]{%
  \IfFileExists{figures/goal_cases/#1.jpg}%
    {\includegraphics[width=0.31\linewidth,height=0.174\linewidth]{figures/goal_cases/#1.jpg}}%
    {\fbox{\parbox[c][0.165\linewidth][c]{0.29\linewidth}{\centering\small [TBD: \detokenize{#1}]}}}}
\newcommand{\goalhead}{%
  \makebox[1.2em]{}\hfill
  \makebox[0.31\linewidth]{\small Current view ($t$)}\hfill
  \makebox[0.31\linewidth]{\small Generated future image ($t+\Delta t$)}\hfill
  \makebox[0.31\linewidth]{\small Executed (actual view)}}

\begin{table}[!ht]
  \centering
  \small
  \caption{Failure attribution and whether later future images correct the error.}
  \label{tab:goal_failures}
  \begin{tabular}{@{}lll@{}}
    \toprule
    Stage & Typical failure & Corrected later? \\
    \midrule
    Future-image prediction & ambiguous grasp pose; wrong side or object & If isolated \\
    Subtask selection & advances after a missed grasp & No \\
    Action planning & motion departs from the future image & If the deviation is small \\
    Execution & object slips or drops & Sometimes, by a new attempt \\
    \bottomrule
  \end{tabular}
\end{table}

\paragraph{When the future image helps.}
The planner follows the future image closely, down to the direction of motion, the
grasp pose and the choice of object. A correct future image therefore steers the
robot through situations that the instruction alone does not resolve. In a novel
layout of whole-body PnP, the cart and the bin stand farther around than in training,
so the usual left turn of about $90^\circ$ leaves the cart at the edge of the view
(Fig.~\ref{fig:goal_cases_help}, left). The future image shows the robot turned
farther, with the cart straight ahead and the bin to its right; the robot keeps
turning, and the view $\Delta t$ later matches the future image.

\begin{figure}[!ht]
  \centering
  \goalhead\\[2pt]
  \goalrow{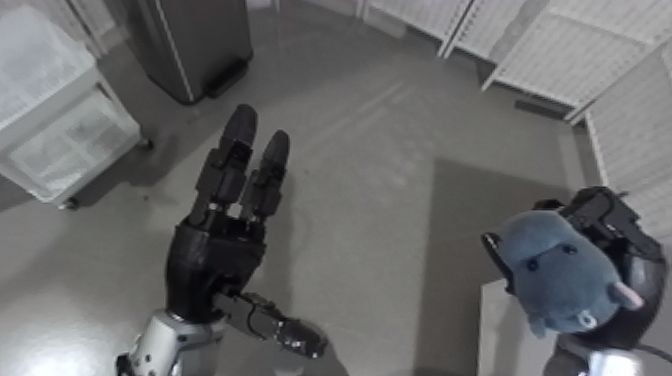}{a}
  \caption{A generated future image in a novel layout of whole-body PnP (``pick up the grey
  hippo toy and place it on the white cart''). After the trained left turn the cart is
  still at the left edge of the view. The generated future image shows the robot turned farther,
  with the cart straight ahead and the bin to its right, a view that does not occur
  in training; the robot keeps turning, and the actual view $\Delta t$ later matches
  the future image.}
  \label{fig:goal_cases_help}
\end{figure}

\paragraph{Ambiguous and misleading future images.}
Because the planner follows the future image this closely, an error in the image
becomes an error in the action. This is the largest group related to the guidance,
about 4\% of the rollouts. When the hand in the future image is blurred, its
orientation is ambiguous and the robot executes one reading of it. With the
caption-only predictor, the hand closes over the bottle from above, palm down, and
the grasp misses (Fig.~\ref{fig:goal_cases_a}a); with our predictor, the future image
shows an upright grasp from the side and the robot lifts the bottle
(Fig.~\ref{fig:goal_cases_a}b). When the future image places the reach on the wrong
side, the robot follows it to the wrong object (Fig.~\ref{fig:goal_cases_a}c).

\begin{figure}[!ht]
  \centering
  \goalhead\\[2pt]
  \goalrow{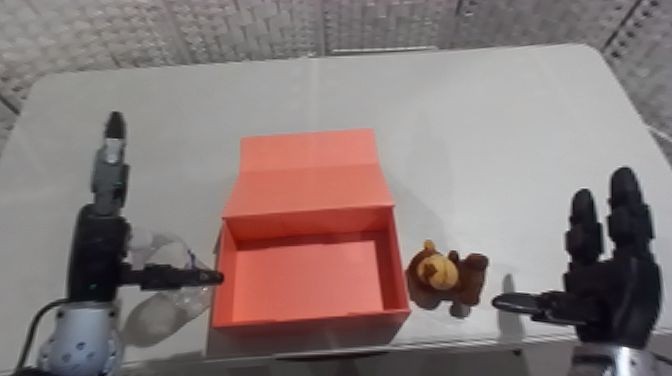}{a}\\[3pt]
  \goalrow{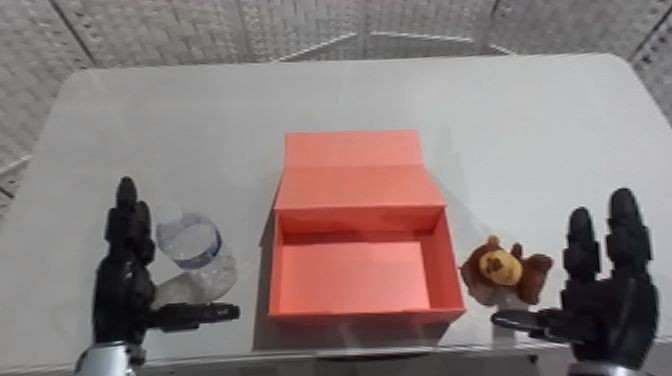}{b}\\[3pt]
  \goalrow{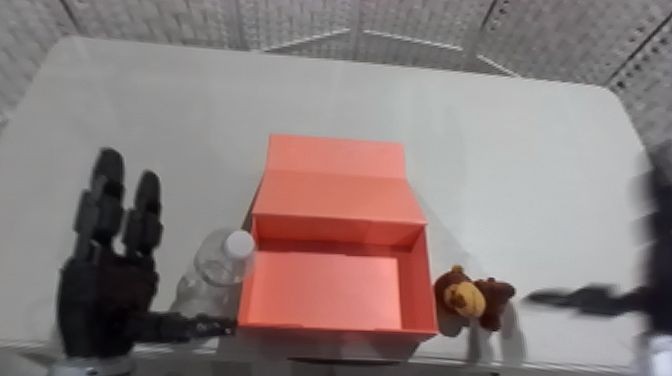}{c}
  \caption{Ambiguous and misleading future images are executed as shown. (a) The hand in the generated future image is blurred and closes over
  the bottle from above, palm down; the robot reproduces this pose, and the grasp
  closes on nothing. (b) The same setting with our predictor: the future image shows
  an upright grasp from the side, and the robot lifts the bottle. (c) During the subtask
  ``grasp the water bottle'', on the left, the future image shows the right hand on the
  monkey, the second object of the instruction, and the robot picks up the monkey
  first.}
  \label{fig:goal_cases_a}
\end{figure}

\paragraph{Infeasible future images from subtask-selection errors.}
The subtask predictor does not check whether a subtask succeeded, so its errors carry
over to the following subtasks. In Fig.~\ref{fig:goal_cases_c}, the grasp of the lion toy
misses, but the predictor switches to placing it. Given this subtask, the world model
renders an infeasible future image, the lion held over the basket while the hand is
empty, and the robot moves its empty hand to the basket (a). Treating the lion as
placed, the predictor moves on to the banana; the future image shows the right hand
reaching for it, and the robot grasps the banana and places it, leaving the lion
outside the basket (b). Later future images cannot correct such an error, since each
of them follows the current subtask.

\begin{figure}[!ht]
  \centering
  \goalhead\\[2pt]
  \goalrow{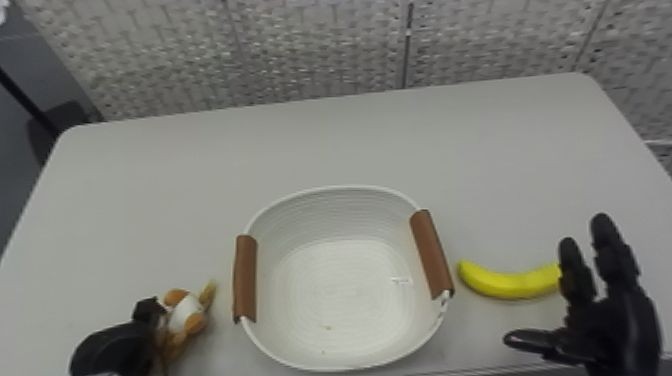}{a}\\[3pt]
  \goalrow{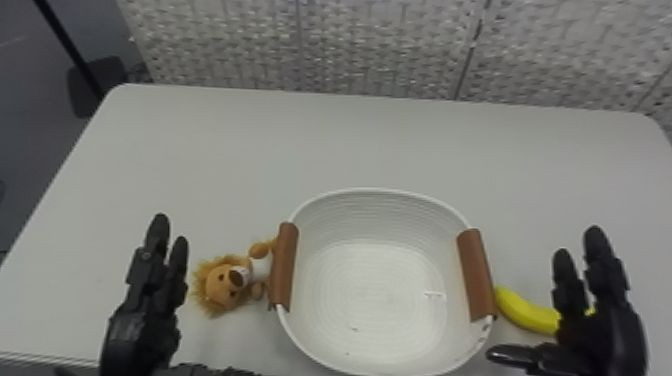}{b}
  \caption{A subtask-selection error and its consequence in one rollout (``pick up
  the yellow lion toy, then the banana, and place them into the white basket'').
  (a) The grasp of the lion has missed, but the subtask has switched to ``place the
  yellow lion toy into the white basket''; the future image shows the lion held over
  the basket, and the robot moves its empty hand there. (b) Treating the lion as
  placed, the predictor moves on to ``pick up the banana''; the future image shows the
  right hand reaching for the banana, and the robot grasps it. The banana is then
  placed, and the lion remains outside the basket.}
  \label{fig:goal_cases_c}
\end{figure}

\paragraph{Correction and propagation.}
The planner sometimes starts a motion that departs from the future image. The error is
corrected in about 1\% of the rollouts and propagates in about 3\%, depending on how far
the robot has deviated. Future images are
regenerated from the current observation every 0.8\,s. A small deviation is corrected:
the robot raises the wrong hand, the next future image still shows the correct one,
and the robot completes the subtask with it (Fig.~\ref{fig:goal_cases_b}a). A large
deviation propagates: once the robot has moved far toward the wrong object, the world
model, conditioned on that state, renders the wrong action, and the action error
becomes an error of the future image (Fig.~\ref{fig:goal_cases_b}b). This is a
limitation of the current world model.

\begin{figure}[!ht]
  \centering
  \goalhead\\[2pt]
  \goalrow{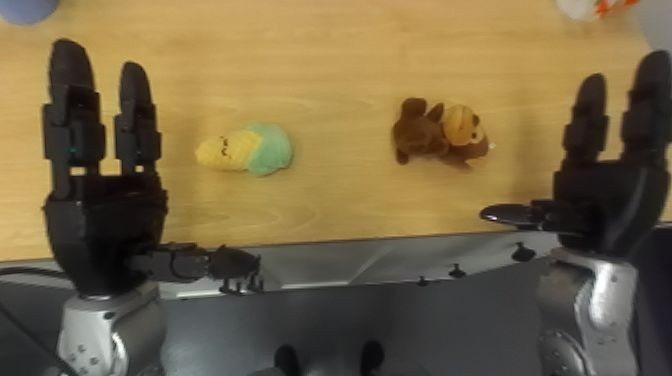}{a}\\[3pt]
  \goalrow{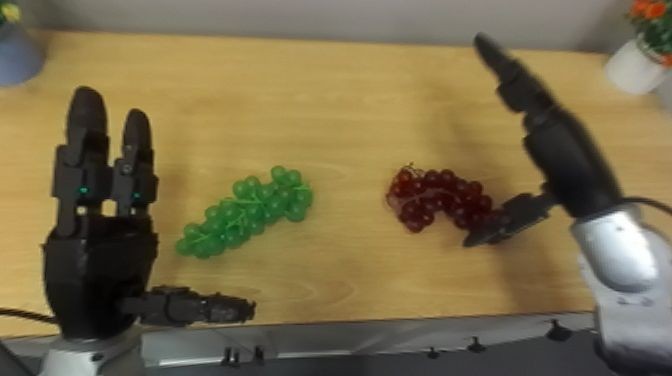}{b}
  \caption{Correction and propagation.
  (a) Both hands are raised, the right one next to the toy on the right; but the future
  image shows the left arm reaching for the corn, and the robot corrects itself and uses the left hand instead. (b) The task asks for the green grapes, and earlier future images
  showed the left hand on the green grapes. At this moment, however, the right hand has drifted far toward the purple grapes on the right; the future image generated from this view shows the right hand grasping, and the robot proceeds with the right hand. }
  \label{fig:goal_cases_b}
\end{figure}

\paragraph{Low-level execution.}
In about 4\% of the rollouts, the future image and the motion agree, but the execution
fails in a detail, for example the grip loosens or the object slips. These failures are
independent of the visual guidance.

\paragraph{Operating boundary.}
Taken together, explicit visual guidance helps when four conditions hold.
(i) The future image is sharp in the details the planner acts on, such as the grasp
pose; the caption-only predictor, with lower image fidelity
(Appendix~\ref{app:ablation}), produces the ambiguous grasp of
Fig.~\ref{fig:goal_cases_a}a. (ii) The horizon suits the task: future images at
$\Delta t = 2.4$--$3.2$\,s work best, and a completion image in place of a future
image lowers success (Appendix~\ref{app:planner_ablation}). (iii) The current subtask is
correct, since every future image follows it (Fig.~\ref{fig:goal_cases_c}). (iv) The
robot has not deviated far from the state that the future image extends; small
deviations are corrected, and large ones propagate (Fig.~\ref{fig:goal_cases_b}a,b).
When these conditions hold, the future image steers the robot in settings that differ
from training, such as novel objects and layouts (Sec.~\ref{sec:exp_real_world},
Fig.~\ref{fig:goal_cases_help}). Since the planner follows the
future image closely, a more accurate world model would directly remove the largest group
of guidance-related failures; the remaining failures are mostly low-level execution
details.

\section{Intervention Protocol of the Long-Horizon Routine}
\label{app:long_protocol}

Each method runs the full routine 10 times. Assistance serves only to make later
stages evaluable and is never credited, and the same protocol applies to all methods.
\emph{When.} A stage is declared failed when the robot makes no progress for more than
45\,s, or when the object reaches a state the robot cannot recover from, such as being
dropped out of reach. The evaluator does not intervene during an ongoing attempt.
\emph{How.} The evaluator restores the state at which the failed stage would have ended,
and nothing beyond it, so that every later stage starts with all earlier stages
completed. After a missed grasp or a dropped object, the object is placed back in the
robot's hand. After a failed placement, the object is put at its target location. After a
stall before the next location, the robot is moved to the location where the stage ends. A hand that is caught, for example on the cart handle
or the basket, is freed. The evaluator never performs any motion of the next stage, and
the policy then continues on its own.
\emph{Scoring.} Task Progress counts only the stages completed by the robot itself, so an
assisted stage receives no credit, and a run is fully autonomous only if it has no
intervention. Table~\ref{tab:long_protocol} reports both.

\begin{table}[H]
  \centering
  \small
  \caption{Long-horizon routine under the intervention protocol (10 runs per method).}
  \label{tab:long_protocol}
  \begin{tabular}{@{}lccc@{}}
    \toprule
    Method & Fully autonomous runs (\%) & Task Progress (\%) & Assisted stages (\%) \\
    \midrule
    $\Psi_0$ & 0 & 68.7 & 31.3 \\
    GR00T N1.7 & 0 & 67.0 & 33.0 \\
    DiT4DiT & 0 & 55.7 & 44.3 \\
    Cosmos3 & 0 & 72.2 & 27.8 \\
    \ours{} & \textbf{30} & \textbf{84.8} & \textbf{15.2} \\
    \bottomrule
  \end{tabular}
\end{table}

\end{document}